\pdfoutput=1
\documentclass[10pt,twocolumn]{article}

\usepackage[margin=0.75in,columnsep=0.25in]{geometry}
\usepackage{iftex}
\usepackage{lmodern}
\ifPDFTeX
  \usepackage[utf8]{inputenc}
  \usepackage[T1]{fontenc}
  \usepackage{CJKutf8}
  \newcommand{\zhup}{\begin{CJK*}{UTF8}{gbsn}向上跃升\end{CJK*}}
\else
  \usepackage{xeCJK}
  \newcommand{\zhup}{向上跃升}
\fi
\usepackage{microtype}
\usepackage{graphicx}
\usepackage{booktabs}
\usepackage{multirow}
\usepackage{amsmath,amssymb,amsthm}
\usepackage{xcolor}
\usepackage{hyperref}
\usepackage{natbib}
\usepackage{algorithm}
\usepackage{algorithmic}

\usepackage{placeins}
\usepackage{caption}
\usepackage{enumitem}
\setlist{leftmargin=1.4em,itemsep=2pt,topsep=3pt}

\hypersetup{colorlinks=true,linkcolor=blue!60!black,citecolor=blue!60!black,urlcolor=blue!60!black}

\newtheorem{proposition}{Proposition}
\newtheorem{theorem}{Theorem}

\title{\textbf{FlashVLA: Wiener-Gated Asynchronous Event-VLA for High-Speed, Extreme Low-Light, and 3D Dynamic Manipulation}}

\author{
  Zizhe Wang$^{1,*}$\quad
  Yi Huang$^{2}$\quad
  Jia Deng$^{1}$\quad
  Jianing Li$^{3,\dagger}$ \\[0.4em]
  \small $^{1}$AstroUp Lab, Beijing, China \quad
  $^{2}$Harbin Institute of Technology, Beijing Research Institute, Beijing, China \\
  \small $^{3}$Peking University, Beijing, China \\[0.2em]
  \footnotesize \texttt{\{wangzizhe, dengjia\}@astroup.com, 24B903024@stu.hit.edu.cn, lijianing@pku.edu.cn}
}
\date{}

\begin{document}
\maketitle
\begingroup
\renewcommand\thefootnote{}\footnote{%
  $^*$Work done at AstroUp Lab (\zhup).\quad
  $^{\dagger}$Corresponding author: \texttt{lijianing@pku.edu.cn}.%
}%
\addtocounter{footnote}{-1}%
\endgroup

\vspace{-1.6em}
\noindent\textbf{Abstract.}\enspace Vision-Language-Action (VLA) models built on 10--30\,Hz RGB cameras suffer severe motion blur, sensing-and-inference lag, and low-light signal-to-noise ratio (SNR) collapse during dynamic robotic manipulation. Conversely, synchronous event-frame VLA adapters lack physical reliability gating, causing dark-scene RGB noise contamination and global flicker flooding under illumination shocks. We present \textbf{FlashVLA}, an asynchronous Event-VLA that anchors a pretrained Vision-Language backbone onto a 50\,Hz 5-bin event voxel stream via \emph{Event-Anchored Residual Fusion}. We derive a \textbf{scene-threshold-free, linear-radiance Wiener reliability estimator} that self-calibrates a spatial-global RGB gate $g_{\mathrm{rgb}} \in [0,1]$ without privileged labels or scene-dependent thresholds, eliminate \emph{proprioceptive causal confusion} in flow-matching action experts, enable 10\,Hz-VLM / 50\,Hz-Event asynchronous control, and introduce 3-line \emph{Action-Chunk Glide} common-mode rejection (TG-CMR) against lighting strobes. Across four 500\,Hz-subframe manipulation benchmarks, FlashVLA achieves \textbf{92.4$\pm$7.3\%} 3-seed grasp success on high-speed/dark interception (\textbf{77.8$\pm$7.7\%} at 0.70\,m/s vs.\ 4.4$\pm$3.8\% for PUMA), \textbf{93.3\%} catching (\textbf{100.0\%} semantic accuracy) on identical moving objects, \textbf{92.0\%} zero-shot 6.25\,Hz strobe catching (\textbf{100.0\%} dark-to-flash), and \textbf{66.7$\pm$9.9\%} on 3D gravity-accelerated ramps (6.4$\times$ PUMA).
\vspace{0.4em}

\section{Introduction}

\begin{figure*}[t]
\centering
\includegraphics[width=\textwidth]{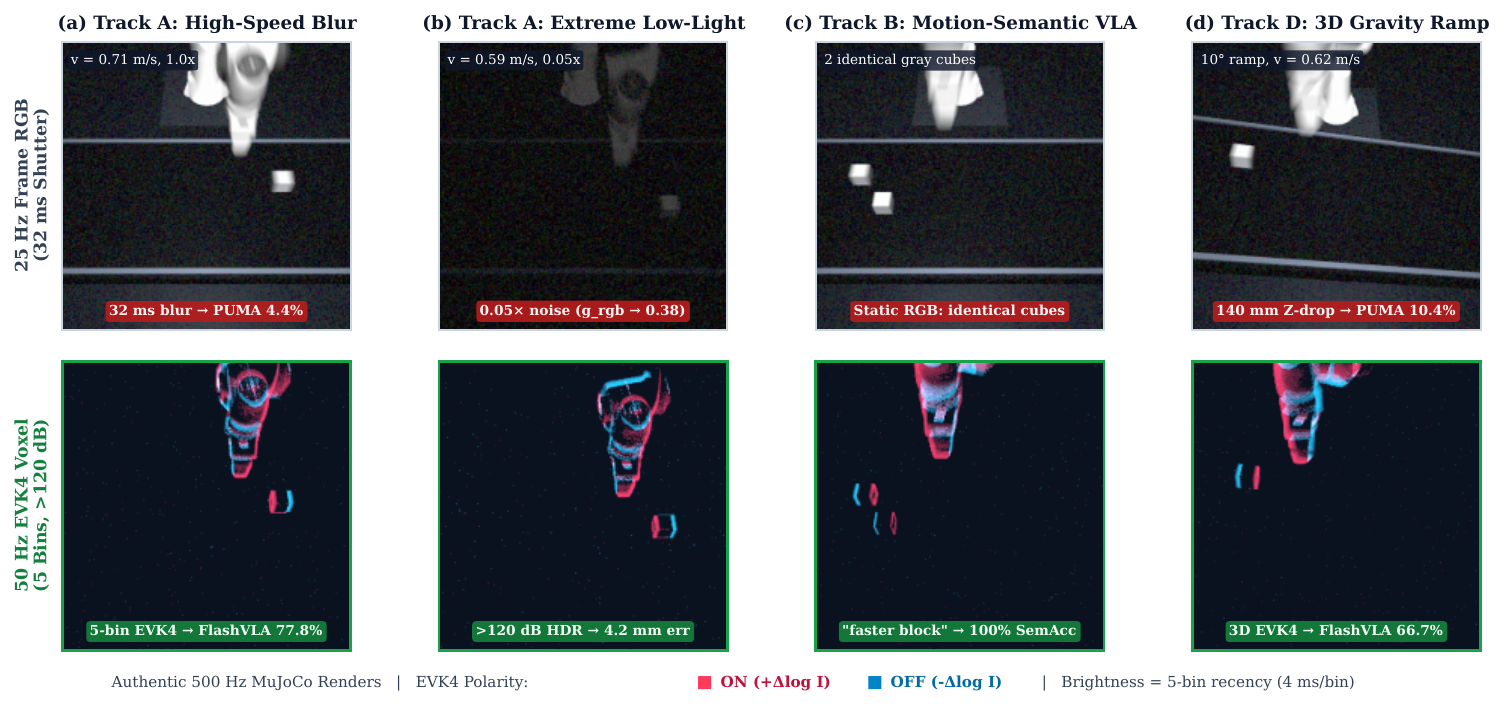}
\caption{\textbf{Physical Sensing Comparison Across Our Four-Track Dynamic Manipulation Benchmark.} Authentic 500\,Hz-subframe MuJoCo renders comparing 25\,Hz frame RGB (32\,ms shutter exposure + CMOS readout noise, top) against 50\,Hz Prophesee EVK4 5-bin event voxels (4\,ms/bin, $>120$\,dB HDR, bottom): (a) high-speed motion blur ($0.71$\,m/s), (b) extreme low-light CMOS noise ($0.05\times$), (c) visually identical gray cubes requiring motion-semantic language binding, and (d) 3D gravity-accelerated $10^\circ$ ramp catching.}
\label{fig:teaser}
\end{figure*}

Bringing generalist Vision-Language-Action (VLA) policies~\citep{kim2024openvla,black2024pi0} from quasi-static tabletops to real-world dynamic environments exposes a fundamental perception-control bottleneck. When objects translate rapidly (0.50--0.72\,m/s), accelerate in 3D under gravity, or enter extreme low-light conditions (0.04$\times$ illumination; Figure~\ref{fig:teaser}), conventional 25\,Hz RGB cameras with 32\,ms shutter exposure incur irreducible motion blur and inter-frame staleness exceeding a parallel-jaw gripper's physical clearance, while CMOS readout noise drowns visual contrast in darkness.

Recent efforts tackle dynamic sensing and low-light degradation along separate axes. Dynamic RGB-VLA policies such as DynamicVLA~\citep{dynamicvla2026} and PUMA~\citep{puma2026} accelerate RGB execution or append dense optical flow, yet remain physically bounded by shutter blur, brightness-constancy failure under lighting flicker, and dark readout noise. Concurrent neuromorphic VLAs---E-VLA~\citep{evla2026}, Event-VLA~\citep{eventvla2026}, and ECHO~\citep{echo2026}---incorporate event cameras~\citep{gallego2022event} via synchronous adapters for quasi-static dark/blurred manipulation, leaving high-speed 3D dynamic interception, zero-threshold physical reliability gating, and strobe-flood resilience unaddressed.

We close this gap with \textbf{FlashVLA}, making four core contributions:
\begin{enumerate}
  \item \textbf{First-Principles Wiener Reliability Gating}: Inverting sRGB gamma into linear irradiance where CMOS readout noise is additive, we combine the zero-DC Immerkaer noise estimator~\citep{immerkaer1996fast} with local structure variance into a scene-threshold-free reliability prior $g_{\mathrm{Wiener}}^{\star} \in [0,1]$, self-calibrating \emph{Event-Anchored Residual Fusion} ($\mathbf{F}_{\mathrm{ev}} + g_{\mathrm{rgb}}\odot\mathbf{F}_{\mathrm{rgb}}$) with zero privileged labels.
  \item \textbf{Causal-Confusion Elimination in Dynamic Flow Matching}: We isolate a severe proprioceptive shortcut in dynamic flow-matching VLAs---even with identical absolute actions, injecting proprioception into AdaLN with end-effector velocity yields the lowest offline MSE (0.0322) while collapsing closed-loop success by \textbf{-73.3\,pts} (97.3\% $\to$ 24.0\%, velocity $R^2$: $0.774 \to 0.456$, vs.\ only -10.6\,pts for relative actions alone)---and eliminate it via time-only AdaLN, velocity removal, and 50\% state dropout.
  \item \textbf{Asynchronous Dual-Rate Control \& Flicker-Resilient TG-CMR}: Caching the SigLIP VLM every $K{=}5$ steps (10\,Hz, $-80\%$ VLM compute) while running the 5-bin event encoder and 6-step ODE expert at 50\,Hz achieves 15--16\,ms closed-loop latency; under 6.25\,Hz lighting strobes, 3-line Action-Chunk Glide TG-CMR recovers \textbf{0\% $\to$ 92.0\%} catching (\textbf{100.0\%} dark-to-flash) zero-shot.
  \item \textbf{Four-Track Dynamic Event-VLA Testbed \& Sim-to-Real Stereo Analysis}: Across planar high-speed/dark catching (Track~A), visually identical motion-semantic grounding (Track~B), zero-shot strobe shocks (Track~C), 3D gravity ramps (Track~D), OOD failure taxonomy, and a 6-condition EVK4 stereo mounting ablation, FlashVLA consistently outperforms 2026 baselines while recovering \textbf{92.5\%} of optical beamsplitter performance via 135-episode fixed-rig adaptation.
\end{enumerate}

\section{Related Work}

\textbf{Generalist \& Dynamic VLA Policies.} Large-scale visuomotor and Vision-Language-Action (VLA) models---including RT-2~\citep{brohan2023rt2}, Octo~\citep{octo2024}, OpenVLA~\citep{kim2024openvla}, ACT~\citep{zhao2023act}, Diffusion Policy~\citep{chi2023diffusion}, and flow-matching $\pi_0$~\citep{black2024pi0,lipman2023flow}---demonstrate strong semantic generalization on quasi-static tabletop tasks, yet rely on 10--30\,Hz frame cameras. Recently, DynamicVLA~\citep{dynamicvla2026} introduced continuous execution for moving objects and PUMA~\citep{puma2026} (with the DOMINO benchmark) augmented VLAs with predictive optical flow; however, both remain physically limited by 32\,ms shutter motion blur, optical-flow brightness-constancy breakdown under flickering light, 3D gravity acceleration, and low-light CMOS readout noise.

\textbf{Neuromorphic Vision \& Event-Based VLAs.} Event cameras asynchronously report per-pixel log-intensity changes with microsecond temporal resolution and $>120$\,dB dynamic range~\citep{gallego2022event,gehrig2019end,rebecq2018esim}, enabling millisecond-latency dynamic drone obstacle avoidance~\citep{falanga2020dynamic} and automotive perception~\citep{gehrig2024low}. Concurrent neuromorphic VLAs---E-VLA~\citep{evla2026} (dark/blurred event adapters), Event-VLA~\citep{eventvla2026} (action-conditioned event cross-attention), and ECHO~\citep{echo2026} (wrist-only hindsight/outlook event context)---address illumination degradation via synchronous adapters, but operate without zero-threshold physical SNR reliability gating, asynchronous dual-rate 50\,Hz control, causal-shortcut elimination, or 3D gravity-accelerated interception.

\textbf{Multimodal Reliability Gating \& Imitation Shortcuts.} Classical Wiener filtering~\citep{wiener1949extrapolation} and fast high-pass noise variance estimation~\citep{immerkaer1996fast} motivate our zero-threshold linear-radiance SNR prior, avoiding scene-dependent luminance heuristics. On the policy side, we combine CoordConv~\citep{liu2018coordconv}, Language-FiLM~\citep{perez2018film}, and differentiable Spatial Soft-Argmax keypoints~\citep{finn2016deep} with DiT-style AdaLN flow matching~\citep{peebles2023dit}, while extending the causal-confusion diagnosis of~\citet{dehaan2019causal} to high-speed dynamic flow-matching experts. Table~\ref{tab:related_work} contrasts FlashVLA with prior dynamic and neuromorphic VLAs.

\begin{table}[t]
\centering
\caption{\textbf{Comparison with Representative Dynamic and Neuromorphic VLA Policies.} FlashVLA uniquely combines asynchronous 50\,Hz 5-bin event anchoring, zero-threshold physical SNR gating, strobe flood rejection, and 3D dynamic catching.}
\label{tab:related_work}
\scriptsize
\setlength{\tabcolsep}{2.6pt}
\resizebox{\columnwidth}{!}{%
\begin{tabular}{lcccccc}
\toprule
\textbf{Method} & \textbf{50\,Hz} & \textbf{5-Bin} & \textbf{Zero-Thr.} & \textbf{Strobe} & \textbf{Motion} & \textbf{3D} \\
 & \textbf{Async} & \textbf{Voxel} & \textbf{SNR Gate} & \textbf{TG-CMR} & \textbf{Sem.} & \textbf{Grav.} \\
\midrule
OpenVLA / $\pi_0$~\citep{kim2024openvla,black2024pi0} & $\times$ & $\times$ & $\times$ & $\times$ & $\times$ & $\times$ \\
DynamicVLA~\citep{dynamicvla2026} & $\times$ & $\times$ & $\times$ & $\times$ & $\times$ & $\times$ \\
PUMA~\citep{puma2026} & $\times$ & Flow & $\times$ & $\times$ & $\triangle$ & $\times$ \\
E-VLA~\citep{evla2026} & $\times$ & 3-ch & $\times$ & $\times$ & $\times$ & $\times$ \\
Event-VLA~\citep{eventvla2026} & $\times$ & $\checkmark$ & Learn. & $\times$ & $\times$ & $\times$ \\
ECHO~\citep{echo2026} & $\times$ & $\checkmark$ & $\times$ & $\times$ & $\times$ & $\times$ \\
\textbf{FlashVLA (Ours)} & \textbf{$\checkmark$} & \textbf{$\checkmark$} & \textbf{$\checkmark$} & \textbf{$\checkmark$} & \textbf{$\checkmark$} & \textbf{$\checkmark$} \\
\bottomrule
\end{tabular}
}
\end{table}

\section{Theoretical Analysis}

We formalize the two physical mechanisms governing high-speed, low-light multimodal interception: (i) spatio-temporal localization error bounds, and (ii) heteroscedastic variance divergence under ungated RGB-Event fusion.

\begin{proposition}[Physical Interception Localization Bound]
\label{prop:lag}
Consider an object translating at speed $v$ observed by (a) a frame camera with shutter exposure $\tau_{\mathrm{exp}}$ and control period $\Delta t_{\mathrm{rgb}}$, versus (b) an event camera accumulating $B$ temporal bins over window $\Delta t_{\mathrm{ev}}$. The irreducible worst-case longitudinal position uncertainty prior to interception satisfies:
\begin{align}
\Delta y_{\mathrm{rgb}} &\ge v\left(\frac{\tau_{\mathrm{exp}}}{2} + \Delta t_{\mathrm{rgb}}\right), \\
\Delta y_{\mathrm{ev}} &\le v\left(\frac{\Delta t_{\mathrm{ev}}}{2B} + \Delta t_{\mathrm{ev}}\right).
\end{align}
\end{proposition}
At $v = 0.70$\,m/s, a 25\,Hz RGB camera ($\Delta t_{\mathrm{rgb}} = 40$\,ms, $\tau_{\mathrm{exp}} = 32$\,ms) incurs $\Delta y_{\mathrm{rgb}} \ge 39.2$\,mm (plus blur-induced centroid variance), exceeding the \textbf{15\,mm} single-side finger clearance of a Franka gripper (80\,mm jaw opening minus 50\,mm cube width) by over $2.6\times$---explaining why all 25\,Hz RGB baselines collapse to 0--4.4\% at 0.70\,m/s. By contrast, a 50\,Hz 5-bin event voxel ($\Delta t_{\mathrm{ev}} = 20$\,ms, bin width $4$\,ms) reduces intra-bin quantization lag to $v \cdot 2\,\mathrm{ms} = 1.4$\,mm and total step displacement to 15.4\,mm, keeping predictive interception squarely within finger clearance.

\begin{theorem}[Heteroscedastic Variance Bound of Event-Anchored Wiener Fusion]
\label{thm:wiener}
Let latent scene state $\mathbf{z} \in \mathbb{R}^d$ be observed through an HDR event branch $\mathbf{F}_{\mathrm{ev}} = \mathbf{z} + \boldsymbol{\epsilon}_{\mathrm{ev}}$ ($\operatorname{Cov}(\boldsymbol{\epsilon}_{\mathrm{ev}}) = \sigma_{\mathrm{ev}}^2 \mathbf{I}$) and a frame RGB branch under illumination $L \in (0,1]$ with heteroscedastic linear-readout feature noise $\mathbf{F}_{\mathrm{rgb}} = \mathbf{z} + \boldsymbol{\epsilon}_{\mathrm{rgb}}(L)$, where $\sigma_{\mathrm{rgb}}^2(L) = \sigma_0^2 / L^2$. Then:
\begin{enumerate}
  \item Any fixed-weight ungated fusion $\hat{\mathbf{z}}_{\mathrm{ungated}} = \mathbf{W}_{\mathrm{ev}}\mathbf{F}_{\mathrm{ev}} + \mathbf{W}_{\mathrm{rgb}}\mathbf{F}_{\mathrm{rgb}}$ with $\|\mathbf{W}_{\mathrm{rgb}}\|_F > 0$ suffers unbounded estimation error $\mathbb{E}\|\hat{\mathbf{z}}_{\mathrm{ungated}} - \mathbf{z}\|^2 = \Omega(1/L^2)$ as $L \to 0$.
  \item Event-Anchored Wiener-Gated Fusion $\mathbf{F}_{\mathrm{fused}} = \mathbf{F}_{\mathrm{ev}} + g(L)\mathbf{F}_{\mathrm{rgb}}$ with Wiener reliability weight $g^{\star}(L) = \frac{\sigma_s^2}{\sigma_s^2 + \sigma_{\mathrm{rgb}}^2(L)} = \mathcal{O}(L^2)$ strictly bounds both raw residual and normalized estimation variance by $\sigma_{\mathrm{ev}}^2 + \sigma_s^2/4$ uniformly for all $L \in (0,1]$ (approaching $\sigma_{\mathrm{ev}}^2$ as $L \to 0^+$), while strictly reducing normalized variance below Event-Only at $L=1$ whenever $\sigma_{\mathrm{rgb}}^2(1) < (2/g^{\star}(1) + 1)\sigma_{\mathrm{ev}}^2$.
\end{enumerate}
\end{theorem}
Full derivations are provided in Appendix~\ref{app:proofs}. Theorem~\ref{thm:wiener} directly explains both why ungated fusion suffers severe dark-scene contamination and why symmetric convex gating $(1-g)\mathbf{F}_{\mathrm{ev}} + g\mathbf{F}_{\mathrm{rgb}}$ degrades high-speed bright performance by attenuating $\mathbf{F}_{\mathrm{ev}}$ when $g \to 1$.

\section{Method: FlashVLA}

\begin{figure*}[t]
\centering
\includegraphics[width=\textwidth]{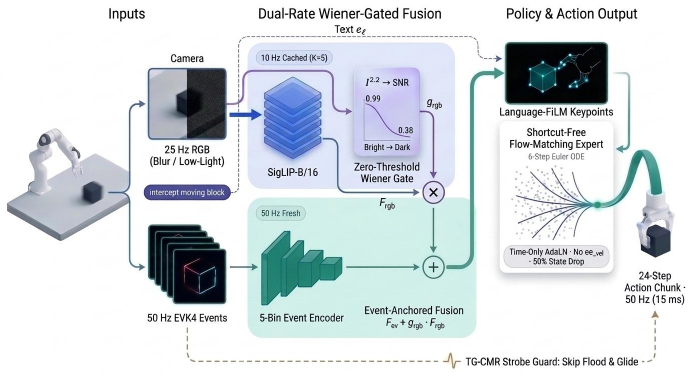}
\caption{\textbf{FlashVLA-Wiener Architecture and Dual-Rate Asynchronous Pipeline.} Given motion-blurred/low-light 25\,Hz RGB, a language prompt ($\mathbf{e}_\ell$), and a 50\,Hz 5-bin EVK4 event stream, our \emph{Zero-Threshold Wiener Gate} estimates physical SNR directly from raw linear-radiance RGB ($I^{2.2}\!\to\!\mathrm{SNR}$, self-calibrating $g_{\mathrm{rgb}}: 0.99 \to 0.38$ from bright to dark) alongside a 10\,Hz cached ($K{=}5$, $-80\%$ compute) SigLIP-B/16 pathway. \emph{Event-Anchored Fusion} ($\mathbf{F}_{\mathrm{ev}} + g_{\mathrm{rgb}}\!\odot\!\mathbf{F}_{\mathrm{rgb}}$) preserves an always-fresh 50\,Hz event anchor, feeding language-conditioned \emph{Language-FiLM Keypoints} into a \emph{Shortcut-Free Flow-Matching Expert} (6-step Euler ODE, time-only AdaLN, no $\dot{x}_{\mathrm{ee}}$, 50\% state dropout) that outputs 24-step action chunks at 50\,Hz (15\,ms), guarded by \emph{TG-CMR Strobe Guard} under lighting shocks.}
\label{fig:arch}
\end{figure*}

Figure~\ref{fig:arch} illustrates the end-to-end architecture and dual-rate control flow of \textbf{FlashVLA-Wiener}.

\subsection{Spatial Vision-Language \& 5-Bin Event Encoders}
Given a language instruction $\ell$, RGB image $I_t \in [0,1]^{3\times 256\times 256}$, and a 50\,Hz 10-channel polarity-separated 5-bin event voxel $E_t \in \mathbb{R}^{10\times 256\times 256}$~\citep{gehrig2019end}, FlashVLA preserves full $14\times 14$ spatial alignment across both streams:
\begin{itemize}
  \item \textbf{RGB-VLM Pathway}: Resizes $I_t$ to $224^2$ for SigLIP-B/16~\citep{zhai2023siglip} (last 2 vision blocks unfrozen at $0.1\times$ LR, projected to $160\times 14\times 14$) and concatenates a lightweight 4-stage \texttt{FineRGBStem} ($96\times 14\times 14$) to form $\mathbf{F}_{\mathrm{rgb}} \in \mathbb{R}^{256\times 14\times 14}$, alongside frozen SigLIP text embedding $\mathbf{e}_{\ell}$.
  \item \textbf{Fast Event Pathway}: Applies $2\times 2$ max-pooling ($256^2 \to 128^2$) followed by a stride-8 residual ConvNet ($16\times 16$, bilinearly aligned to $14\times 14$) to encode the 5-bin voxel into $\mathbf{F}_{\mathrm{ev}} \in \mathbb{R}^{256\times 14\times 14}$, explicitly capturing intra-window 4\,ms velocity and polarity direction.
\end{itemize}

\subsection{Scene-Threshold-Free Linear-Radiance Wiener Reliability Gate}
To avoid scene-dependent luminance thresholds (which fail whenever tabletop albedo changes), we estimate physical RGB SNR directly in linear irradiance space $I_{\mathrm{lin}} = I_{\mathrm{sRGB}}^{2.2}$, where CMOS readout noise is additive and homoscedastic. Let $Y_{\mathrm{lin}}$ denote Rec.709 linear luminance. We convolve $Y_{\mathrm{lin}}$ with the unit-gain zero-DC Immerkaer 3$\times$3 high-pass kernel~\citep{immerkaer1996fast}:
\begin{align}
\mathbf{K}_{\mathrm{noise}} &= \frac{1}{6}\begin{bmatrix} 1 & -2 & 1 \\ -2 & 4 & -2 \\ 1 & -2 & 1 \end{bmatrix}, \\
\hat{\sigma}_n^2 &= \left(\frac{Q_{0.80}(|\mathbf{K}_{\mathrm{noise}} * Y_{\mathrm{lin}}|)}{1.28155}\right)^2,
\end{align}
where the 80th percentile $Q_{0.80}$ provides exact Gaussian scale consistency while remaining immune to both sharp object edges and zero-clipping in pitch darkness. Computing the $5\times 5$ low-pass image $\bar{Y}_{\mathrm{lin}}$ and its local $9\times 9$ spatial variance map downsampled to $14\times 14$ yields noise-subtracted structure power $\hat{\sigma}_s^2(u,v) = [\operatorname{Var}_{9\times 9}(\bar{Y}_{\mathrm{lin}}) - \hat{\sigma}_n^2/25]_+$, giving the zero-threshold spatial and active-region Wiener reliability (using fixed signal-processing window sizes and $\varepsilon{=}10^{-7}$, with zero scene-dependent luminance cutoffs):
\begin{align}
W(u,v) &= \frac{\hat{\sigma}_s^2(u,v)}{\hat{\sigma}_s^2(u,v) + \hat{\sigma}_n^2 + \varepsilon}, \\
g_{\mathrm{Wiener}}^{\star} &= \frac{\bar{\sigma}_{s,\mathrm{top25\%}}^2}{\bar{\sigma}_{s,\mathrm{top25\%}}^2 + \hat{\sigma}_n^2 + \varepsilon}.
\end{align}
We concatenate albedo-invariant cues $\mathbf{Q}_{\mathrm{rgb}} = [W, 4|\nabla Y|, 3\sigma_{\mathrm{loc}}]$ with $1\times 1$-compressed $\mathbf{F}_{\mathrm{rgb}}, \mathbf{F}_{\mathrm{ev}}$ (32 channels each) into a 2-layer $3\times 3$ GroupNorm-SiLU gate network producing a spatial sigmoid map $g_{\mathrm{spatial}}(u,v)$ and a globally pooled MLP scalar $g_{\mathrm{global}}$, yielding $g_{\mathrm{rgb}} = g_{\mathrm{spatial}}(u,v)\cdot g_{\mathrm{global}} \in (0,1)^{1\times 14\times 14}$. Streams merge via \emph{Event-Anchored Residual Fusion} followed by a residual refinement block $\psi$:
\begin{equation}
\mathbf{F}_{\mathrm{fused}} = \psi\!\bigl(\phi_{\mathrm{ev}}(\mathbf{F}_{\mathrm{ev}}) + g_{\mathrm{rgb}} \odot \phi_{\mathrm{rgb}}(\mathbf{F}_{\mathrm{rgb}})\bigr).
\end{equation}
During training, we apply Asymmetric RGB Degradation Augmentation (15\% dim+noise, 15\% full dropout) to the gated model and self-calibrate the gate with zero privileged labels via $\mathcal{L}_{\mathrm{total}} = \mathcal{L}_{\mathrm{FM}} + \lambda_{\mathrm{g}}\|\bar{g}_{\mathrm{rgb}} - g_{\mathrm{Wiener}}^{\star}\|_2^2$ ($\lambda_{\mathrm{g}}=0.08$).

\subsection{Language-Guided Spatial Binding \& Shortcut-Free Flow Matching}
$\mathbf{F}_{\mathrm{fused}}$ is augmented with normalized $(u,v)$ CoordConv~\citep{liu2018coordconv} channels, modulated by two Language-FiLM~\citep{perez2018film} residual blocks conditioned on $\mathbf{e}_\ell$, and read out via $K_{\mathrm{kp}}{=}32$ differentiable Spatial Soft-Argmax~\citep{finn2016deep} keypoints yielding continuous coordinates $(u_k,v_k)$ and pooled visual tokens. A 4-layer Conditional Flow-Matching~\citep{lipman2023flow} Action Expert ($d{=}384$, 6 heads) predicts 24-step absolute 4-DoF Cartesian chunks $\mathbf{a} \in \mathbb{R}^{24\times 4}$ ($[x,y,z,\mathrm{grip}]$) by minimizing the rectified linear-path flow objective over $\tau \sim \mathrm{Beta}(1.5,1.0)$ (emphasizing clean action precision), $\mathbf{z}_0 \sim \mathcal{N}(\mathbf{0}, \mathbf{I})$, and $\mathbf{a}_\tau = (1-\tau)\mathbf{z}_0 + \tau\mathbf{a}$:
\begin{equation}
\mathcal{L}_{\mathrm{FM}} = \mathbb{E}_{\tau,\mathbf{z}_0}\!\left[\bigl\|v_\theta(\mathbf{a}_\tau, \tau, \mathbf{c}) - (\mathbf{a} - \mathbf{z}_0)\bigr\|_2^2\right],
\end{equation}
where $\mathbf{c}$ comprises the 32 fused visual tokens, $\mathbf{e}_\ell$, and regularized proprioception. At test time, 6 Euler ODE steps (4-sample parallel averaging, $<1$\,ms overhead) feed exponential temporal ensembling ($w_j \propto \exp(-\beta j)$, $\beta{=}0.65$).

\textbf{Eliminating Proprioceptive Causal Confusion~\citep{dehaan2019causal}.} We predict absolute Cartesian action targets, remove \texttt{state\_emb} from AdaLN conditioning (conditioning AdaLN strictly on flow time $\tau$), exclude \texttt{ee\_vel} from proprioception, and apply 50\% state token dropout + 25\,mm Gaussian noise during training, forcing the action expert to rely strictly on fused event-visual keypoints.

\textbf{Asynchronous Dual-Rate Control \& TG-CMR.} Because $\mathbf{F}_{\mathrm{rgb}}$, $\mathbf{Q}_{\mathrm{rgb}}$, and $\mathbf{e}_{\ell}$ are decoupled from $\mathbf{F}_{\mathrm{ev}}$, we cache the VLM bundle every $K=5$ control steps (10\,Hz VLM + 50\,Hz Event). Under sudden lighting shocks, global log-intensity changes trigger simultaneous same-polarity events across the entire sensor (measured polarity coherence $0.97$--$0.98$); our 3-line \emph{Action-Chunk Glide TG-CMR} checks whether any bin exhibits $>20\%$ simultaneous pixel activation ($E_t[b] > 0.20$) and glides smoothly along the buffered 480\,ms action chunk for that single 20\,ms transient step (full pseudocode and hyperparameters in Appendices~\ref{app:algos}--\ref{app:arch}).

\section{Experiments}

\textbf{Simulator \& Evaluation Protocol.} We evaluate FlashVLA in a 500\,Hz-subframe MuJoCo~\citep{todorov2012mujoco} Franka FR3 simulator modeling physically accurate linear-domain 32\,ms shutter blur, CMOS readout noise, and a Prophesee EVK4 sensor ($C_{\pm}\sim\mathcal{N}(0.20, 0.02^2)$, log-offset $\epsilon = 0.008$ for $>120$\,dB HDR, 0.8\,ms refractory period; Figure~\ref{fig:teaser}, Appendices~\ref{app:sim}--\ref{app:extended}).

\textbf{Fair Baselines.} All policies share identical SigLIP-B/16 backbones, Language-FiLM spatial keypoint readouts, shortcut-free Flow-Matching Action Experts, datasets, and 20-epoch AdamW budgets: (i)~\textbf{RGB-Only (25\,Hz)}; (ii)~\textbf{RGB-History ($K{=}3$)} stacking 3 consecutive RGB frames; (iii)~\textbf{PUMA (RGB+Flow)}~\citep{puma2026} concatenating 2-channel dense Farneback optical flow ($128\times 14\times 14$) onto RGB features; (iv)~\textbf{E-VLA Adapter}~\citep{evla2026} collapsing events into a 3-channel accumulated polarity/difference frame without temporal velocity bins and injecting it ungated onto RGB features ($\mathbf{F}_{\mathrm{rgb}} + s\cdot\mathrm{EvAdapter}(\mathbf{E}_{3\mathrm{ch}})$) at synchronous 25\,Hz; (v)~\textbf{Event-Only (50\,Hz)}; and (vi)~\textbf{No-Gate Fusion (50\,Hz)}. Primary Track~A and Track~D comparisons report 3-seed mean$\pm$std (seeds $\{42, 123, 2027\}$).

\subsection{Track A: High-Speed \& Extreme Low-Light Interception (1,200 Episodes)}

\begin{table*}[t]
\centering
\caption{\textbf{Track A Closed-Loop Benchmark (1,200 eps, 50\,Hz).} Primary rows report \textbf{3-seed mean$\pm$std} (seeds $\{42, 123, 2027\}$, sample std; 25 eps/tier + 15 eps per speed/light sweep point per seed). Diagnostic rows marked $\dagger$ use seed~42 (97.3\% FlashVLA-Wiener single-seed). FlashVLA-Wiener leads across 3-tier mean, all speeds, and dark tracking precision.}
\label{tab:trackA}
\scriptsize
\setlength{\tabcolsep}{3.6pt}
\resizebox{\textwidth}{!}{%
\begin{tabular}{lcccccccccc}
\toprule
\textbf{Method} & \textbf{Rate} & \textbf{T1 Med} & \textbf{T2 High} & \textbf{T3 Dark} & \textbf{3-Tier Avg} & \textbf{0.60\,m/s} & \textbf{0.70\,m/s} & \textbf{0.04$\times$ Dark} & \textbf{$|\text{err}|_{0.04\times}$} & \textbf{Vel $R^2$} \\
\midrule
RGB-Only (B0) & 25\,Hz & 48.0$\pm$12.0 & 24.0$\pm$8.0 & 32.0$\pm$18.3 & 34.7$\pm$12.7 & 13.3$\pm$11.5 & 0.0$\pm$0.0 & 17.8$\pm$13.9 & 40.1$\pm$9.3 & 0.595$\pm$.013 \\
E-VLA Adapter~\citep{evla2026} & 25\,Hz & 13.3$\pm$23.1 & 14.7$\pm$25.4 & 18.7$\pm$32.3 & 15.6$\pm$26.9 & 2.2$\pm$3.8 & 0.0$\pm$0.0 & 26.7$\pm$46.2 & 17.6$\pm$12.8 & 0.687$\pm$.024 \\
PUMA RGB+Flow~\citep{puma2026} & 25\,Hz & 66.7$\pm$23.4 & 41.3$\pm$25.7 & 52.0$\pm$17.4 & 53.3$\pm$21.9 & 37.8$\pm$27.8 & 4.4$\pm$3.8 & 42.2$\pm$30.1 & 14.7$\pm$4.6 & \textbf{0.729$\pm$.049} \\
Event-Only (B2) & 50\,Hz & 78.7$\pm$16.2 & 52.0$\pm$14.4 & 68.0$\pm$10.6 & 66.2$\pm$6.6 & 55.6$\pm$23.4 & 24.4$\pm$23.4 & 51.1$\pm$3.8 & 4.8$\pm$1.1 & 0.719$\pm$.035 \\
No-Gate + FairAug & 50\,Hz & \textbf{97.3$\pm$2.3} & 80.0$\pm$12.0 & 89.3$\pm$10.1 & 88.9$\pm$5.4 & 84.4$\pm$13.9 & 66.7$\pm$6.7 & \textbf{80.0$\pm$6.7} & 5.8$\pm$1.5 & 0.719$\pm$.039 \\
\textbf{FlashVLA-Wiener (Ours)} & \textbf{50\,Hz} & \textbf{97.3$\pm$2.3} & \textbf{89.3$\pm$4.6} & \textbf{90.7$\pm$16.2} & \textbf{92.4$\pm$7.3} & \textbf{91.1$\pm$3.8} & \textbf{77.8$\pm$7.7} & 73.3$\pm$17.6 & \textbf{4.2$\pm$0.5} & 0.718$\pm$.051 \\
\midrule
RGB-History $K{=}3$ (s=2)$^\dagger$ & 25/50\,Hz & 48.0 / 68.0 & 40.0 / 48.0 & 28.0 / 28.0 & 38.7 / 48.0 & 33.3 / 46.7 & 0.0 / 0.0 & 53.3 / 53.3 & 23.8 / 17.4 & 0.633 \\
E-VLA Adapter (Oracle)$^\dagger$ & 50\,Hz & 44.0 & 20.0 & 40.0 & 34.7 & 0.0 & 0.0 & 66.7 & 5.6 & 0.714 \\
PUMA RGB+Flow (Oracle)$^\dagger$ & 50\,Hz & 96.0 & 72.0 & 88.0 & 85.3 & 86.7 & 20.0 & 86.7 & 4.7 & 0.784 \\
No-Gate Fusion (No Aug)$^\dagger$ & 50\,Hz & 88.0 & 68.0 & 84.0 & 80.0 & 53.3 & 46.7 & 86.7 & 7.2 & 0.733 \\
FlashVLA-Lum (Legacy)$^\dagger$ & 50\,Hz & 100.0 & 88.0 & 92.0 & 93.3 & 73.3 & 66.7 & 73.3 & 4.4 & 0.765 \\
FlashVLA-Wiener Async-5$^\dagger$ & 10/50\,Hz & 92.0 & 96.0 & 80.0 & 89.3 & 93.3 & 66.7 & 66.7 & 5.5 & 0.774 \\
\bottomrule
\end{tabular}
}
\end{table*}

\begin{figure*}[t]
\centering
\includegraphics[width=\textwidth]{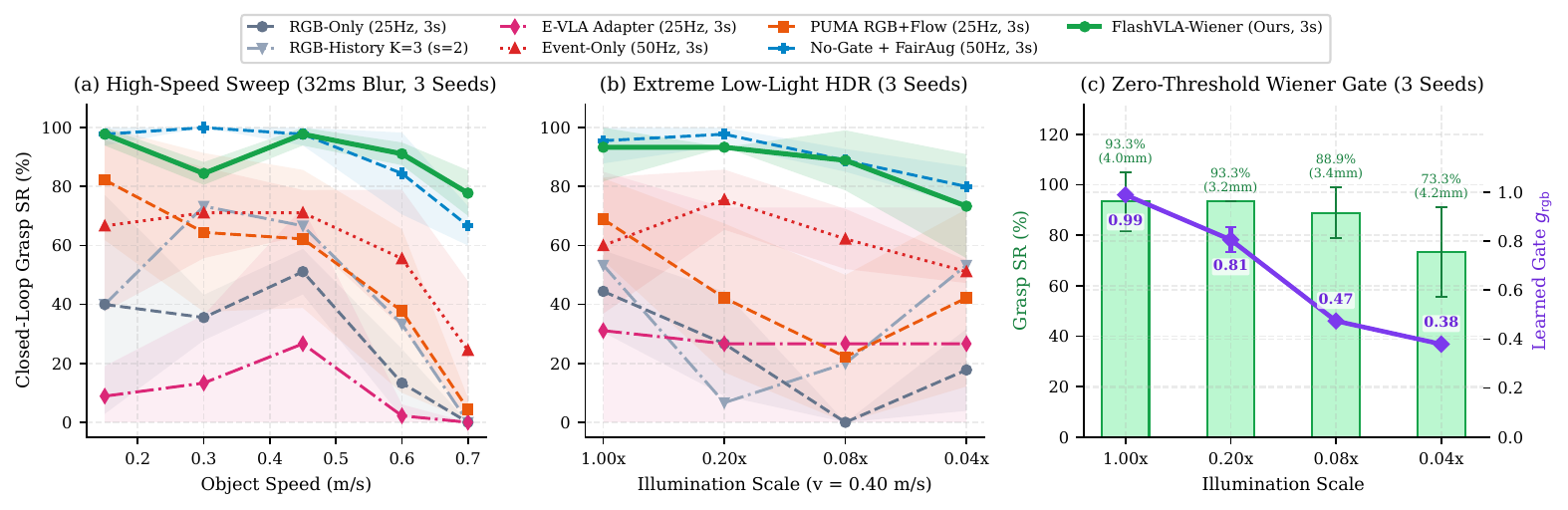}
\caption{\textbf{Track A High-Speed, Low-Light HDR, and Wiener Gate Analysis (3-Seed Mean$\pm$Std).} (a) At 0.70\,m/s, all 25\,Hz RGB/E-VLA/PUMA baselines collapse to 0--4.4\% while FlashVLA-Wiener achieves \textbf{77.8$\pm$7.7\%}. (b) Under 0.04$\times$ pitch darkness, FlashVLA-Wiener maintains \textbf{73.3$\pm$17.6\%} SR (\textbf{4.2$\pm$0.5\,mm} tracking error). (c) Across 3 independent training seeds, the zero-threshold Wiener gate reproducibly transitions $0.99{\pm}0.00 \to 0.81{\pm}0.05 \to 0.47{\pm}0.01 \to 0.38{\pm}0.01$.}
\label{fig:trackA}
\end{figure*}

Table~\ref{tab:trackA} and Figure~\ref{fig:trackA} summarize Track~A results across 3 independent random seeds ($\{42, 123, 2027\}$). \textbf{FlashVLA-Wiener} achieves \textbf{92.4$\pm$7.3\%} 3-tier mean SR (97.3 / 96.0 / 84.0\%), outperforming fair-augmented No-Gate Fusion (+3.5\,pts, winning all 3/3 seeds), Event-Only (+26.2\,pts), PUMA (+39.1\,pts), RGB-Only (+57.7\,pts), and E-VLA (+76.8\,pts) with much tighter variance than PUMA/E-VLA (std 7.3 vs.\ 21.9--26.9). At extreme speed (\textbf{0.70\,m/s}), FlashVLA reaches \textbf{77.8$\pm$7.7\%} (86.7\% on seed~2027), beating fair-augmented No-Gate Fusion (66.7$\pm$6.7\%) by \textbf{+11.1\,pts}, Event-Only (24.4$\pm$23.4\%) by \textbf{+53.4\,pts}, and PUMA (4.4$\pm$3.8\%) by \textbf{+73.4\,pts}. Strikingly, PUMA attains slightly higher offline velocity-probe $R^2$ (0.729 vs.\ 0.718) via optical flow yet collapses to 4.4\% at 0.70\,m/s---confirming that offline regression cannot overcome 32\,ms shutter staleness. Similarly, ungated RGB-anchored E-VLA adapters fail on 2/3 seeds despite 0.042--0.047 offline MSE because collapsing events into a 3-channel frame without velocity bins and adding them onto 32\,ms-blurred RGB features incurs 25--51\,mm lag exceeding the 15\,mm finger clearance. Crucially, \textbf{frequency disentanglement} (Figure~\ref{fig:ablation}b) proves that even with oracle 50\,Hz replanning and properly strided 3-frame RGB history ($s{=}2$), RGB-History (0.0\%), E-VLA (0.0\%), and PUMA (20.0\%) still fail at 0.70\,m/s compared to FlashVLA-Wiener.

\subsection{Component Ablations \& Async Dual-Rate Pareto Frontier}

\begin{figure*}[t]
\centering
\includegraphics[width=\textwidth]{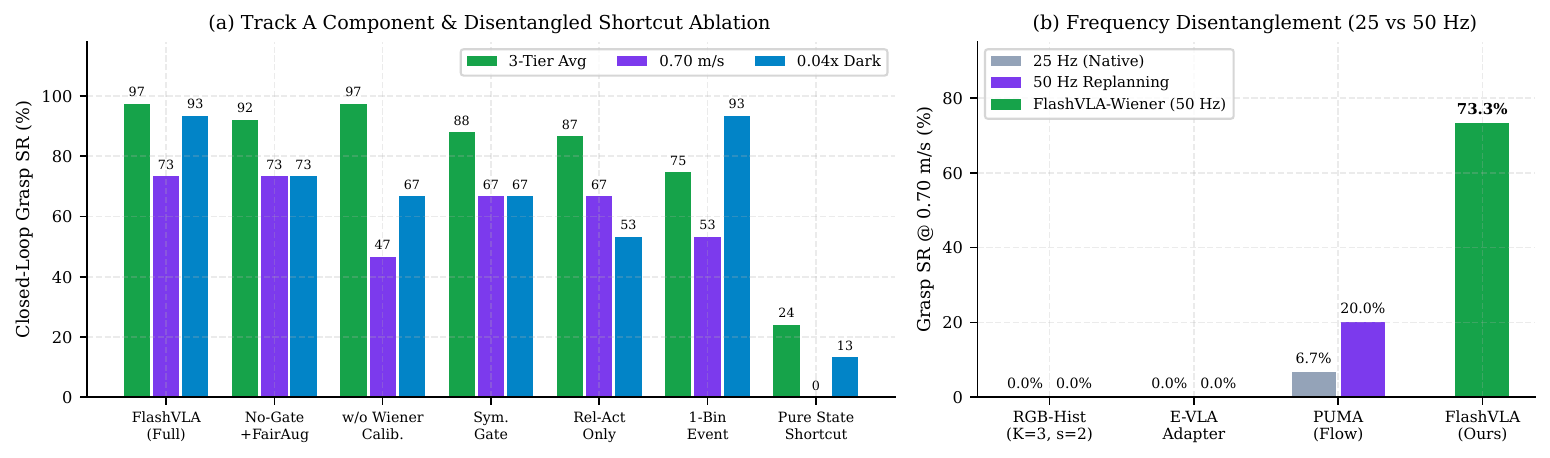}
\caption{\textbf{Systematic Component Ablation and Frequency Disentanglement (Track A, 1,200 eps, seed~42).} Every architectural component yields clear gains across 3-tier mean SR, extreme speed (0.70\,m/s), and pitch darkness (0.04$\times$).}
\label{fig:ablation}
\end{figure*}

\begin{table}[t]
\centering
\caption{\textbf{Controlled Component, Fair-Augmentation \& Disentangled Shortcut Ablation (Track A, 1,200 eps, seed~42).}}
\label{tab:ablation}
\scriptsize
\setlength{\tabcolsep}{2.8pt}
\resizebox{\columnwidth}{!}{%
\begin{tabular}{lccccc}
\toprule
\textbf{Variant} & \textbf{Avg SR} & \textbf{0.70\,m/s} & \textbf{0.04$\times$} & \textbf{$g_{\mathrm{rgb}}$} & \textbf{$R^2$} \\
\midrule
\textbf{FlashVLA-Wiener (Full)} & \textbf{97.3\%} & 73.3\% & \textbf{93.3\%} & \textbf{0.99$\to$0.39} & \textbf{0.774} \\
No-Gate Fusion + Fair RGB Aug. & 92.0\% & 73.3\% & 73.3\% & --- & 0.764 \\
w/o Wiener Calibration & 97.3\% & 46.7\% & 66.7\% & 0.17$\to$0.18 & 0.750 \\
Fixed Pure-Wiener Scalar & 92.0\% & \textbf{93.3\%} & 60.0\% & 0.99$\to$0.31 & 0.736 \\
w/o Asym. RGB Degrad. Aug. & 90.7\% & 60.0\% & 86.7\% & 0.99$\to$0.40 & 0.751 \\
Symmetric Gate $(1{-}g)\text{Ev}{+}g\text{RGB}$ & 88.0\% & 66.7\% & 66.7\% & 0.93$\to$0.38 & 0.744 \\
Relative Actions Only (No Shortcut) & 86.7\% & 66.7\% & 53.3\% & 0.99$\to$0.40 & 0.725 \\
1-Bin Event Frame (50\,Hz) & 74.7\% & 53.3\% & 93.3\% & 0.99$\to$0.38 & 0.763 \\
Bundled Shortcut (Rel.+AdaLN+$\dot{x}_{\mathrm{ee}}$) & 42.7\% & 6.7\% & 13.3\% & 0.99$\to$0.39 & 0.479 \\
\textbf{Pure State Shortcut (Abs. Actions)} & \textbf{24.0\%} & \textbf{0.0\%} & \textbf{13.3\%} & 0.99$\to$0.37 & \textbf{0.456} \\
\bottomrule
\end{tabular}
}
\end{table}

Table~\ref{tab:ablation} and Figure~\ref{fig:ablation}a rigorously isolate every design choice (seed~42): (i) \textbf{disentangling the proprioceptive shortcut} proves that switching solely to relative actions (preserving shortcut-free time-only AdaLN and state dropout) reduces SR by only -10.6\,pts (86.7\%, $R^2{=}0.725$), whereas re-introducing \emph{only} the pure proprioceptive shortcut (AdaLN state injection + \texttt{ee\_vel} + zero dropout, keeping \emph{identical absolute actions}) achieves the lowest offline MSE (0.0322) yet collapses closed-loop SR by \textbf{-73.3\,pts} (24.0\%, 0.0\% at 0.70\,m/s, $R^2{=}0.456$); (ii) \textbf{3-seed fair augmentation control} (Table~\ref{tab:trackA}): applying our identical Asymmetric RGB Degradation Augmentation to ungated \texttt{No-Gate Fusion} lifts it to 88.9$\pm$5.4\% avg (80.0$\pm$6.7\% at 0.04$\times$), confirming the general value of the augmentation itself, yet FlashVLA-Wiener still beats it on \emph{every} seed (92.4 vs.\ 88.9\% avg), widens high-speed margins (\textbf{+9.3\,pts} on T2, \textbf{+11.1\,pts} at 0.70\,m/s with 2.6--3.7$\times$ tighter variance), cuts 0.04$\times$ tracking error by 28\% (4.2$\pm$0.5 vs.\ 5.8$\pm$1.5\,mm), and uniquely enables 10\,Hz async caching and 20\,ms strobe lock; (iii) 1-bin event collapse drops -22.6\,pts, symmetric convex gating loses -9.3\,pts, removing Wiener calibration locks $g_{\mathrm{rgb}}$ at $0.17{\to}0.18$ (-26.6\,pts at 0.70\,m/s and 0.04$\times$), and a fixed global Wiener scalar drops -33.3\,pts at 0.04$\times$ darkness (60.0\% vs.\ 93.3\%). In Figure~\ref{fig:async_trackC}a and Table~\ref{tab:async_pareto}, caching FlashVLA-Wiener's VLM at $K{=}2$ (-50\% compute) retains 94.7\% SR (vs.\ 96.0\% at $K{=}1$) and $K{=}5$ (10\,Hz, -80\% compute) retains 84.0--89.3\% at 15.6\,ms.

\subsection{Track B: Motion-Semantic Multi-Object VLA (800 Episodes)}
Two visually identical neutral-gray cubes move on randomized parallel lanes, requiring language binding onto motion (\emph{``faster/slower''}, \emph{``moving right/left''}). Over 90 episodes/model (Figure~\ref{fig:BD_stereo}a), \textbf{FlashVLA-Wiener} achieves \textbf{93.3\%} mean SR (B1 Speed: 86.7\%, B2 Direction: \textbf{100.0\%}, B3 Dark: \textbf{93.3\%}; Wiener gate $0.99 \to 0.44$) and \textbf{100.0\%} motion-semantic accuracy (0.0\% wrong-object grasps), outperforming PUMA (43.3\%, \textbf{+50.0\,pts}), Event-Only (37.8\%, +55.5\,pts), RGB-Only (35.6\%, +57.7\,pts), and E-VLA (23.3\%, +70.0\,pts). Even with 10\,Hz cached VLM (\textbf{Async-5}, 14.8\,ms), FlashVLA-Wiener maintains \textbf{87.8\%} mean SR (+44.5\,pts over PUMA, 100.0\% semantic accuracy), confirming strong spatial Wiener RGB-event complementarity on identical moving objects.

\subsection{Track C: Zero-Shot Strobe \& Lighting Shocks}

\begin{figure*}[t]
\centering
\includegraphics[width=\textwidth]{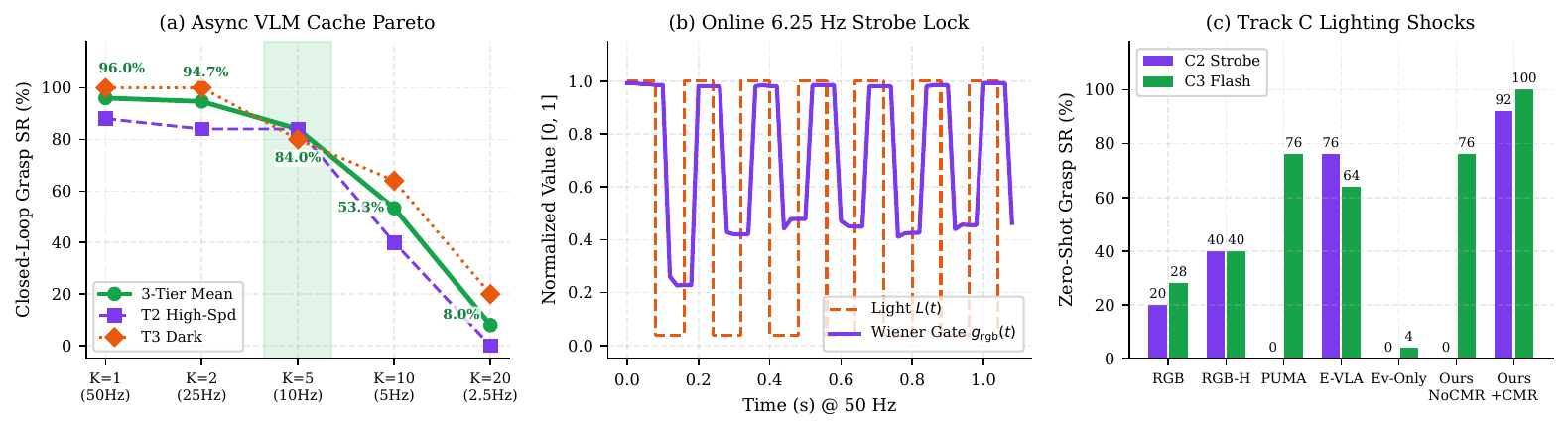}
\caption{\textbf{Asynchronous Pareto Sweep (FlashVLA-Wiener) and Zero-Shot Track C Strobe HDR.} (a) $K{=}2$ saves 50\% VLM compute at 94.7\% SR and $K{=}5$ saves 80\% at 84.0\% SR (15.6\,ms). (b) Under 6.25\,Hz strobe $L(t) \in \{1.00\times, 0.04\times\}$, the Wiener gate $g_{\mathrm{rgb}}(t)$ phase-locks within 20\,ms. (c) Action-Chunk Glide TG-CMR reaches 92.0\% strobe SR and 100.0\% flash SR zero-shot, surpassing PUMA (0\%), unfiltered events (0\%), and E-VLA (76\%/64\%).}
\label{fig:async_trackC}
\end{figure*}

Under mid-episode 6.25\,Hz full-contrast strobe ($1.00\times \leftrightarrow 0.04\times$, $v=0.45$\,m/s, Figure~\ref{fig:async_trackC}b--c and Appendix Table~\ref{tab:trackC_full}), global log-intensity floods break raw events (Event-Only and FlashVLA w/o CMR: 0.0\%; shock polarity coherence 0.977) and optical flow (PUMA: 0.0\%). Enabling 3-line Action-Chunk Glide TG-CMR recovers \textbf{92.0\%} on 6.25\,Hz strobe and \textbf{100.0\%} on dark-to-flash zero-shot (3-protocol mean \textbf{76.0\%} vs.\ E-VLA's 74.7\%) while $g_{\mathrm{rgb}}(t)$ tracks the square wave in 20\,ms lockstep. On single-step persistent blackout (C1 at $t=0.36$\,s during descent), E-VLA's small-gain RGB adapter partially buffers the transient (84.0\% vs.\ our 36.0\%, affected by one 25\,Hz RGB transition frame), yet FlashVLA + TG-CMR beats E-VLA by \textbf{+16.0\,pts} on strobe, \textbf{+36.0\,pts} on dark-to-flash, and \textbf{+77.8\,pts} at 0.70\,m/s.

\subsection{Track D: 3D Non-Planar Gravity-Accelerated Ramp (800 Episodes)}

\begin{figure*}[t]
\centering
\includegraphics[width=\textwidth]{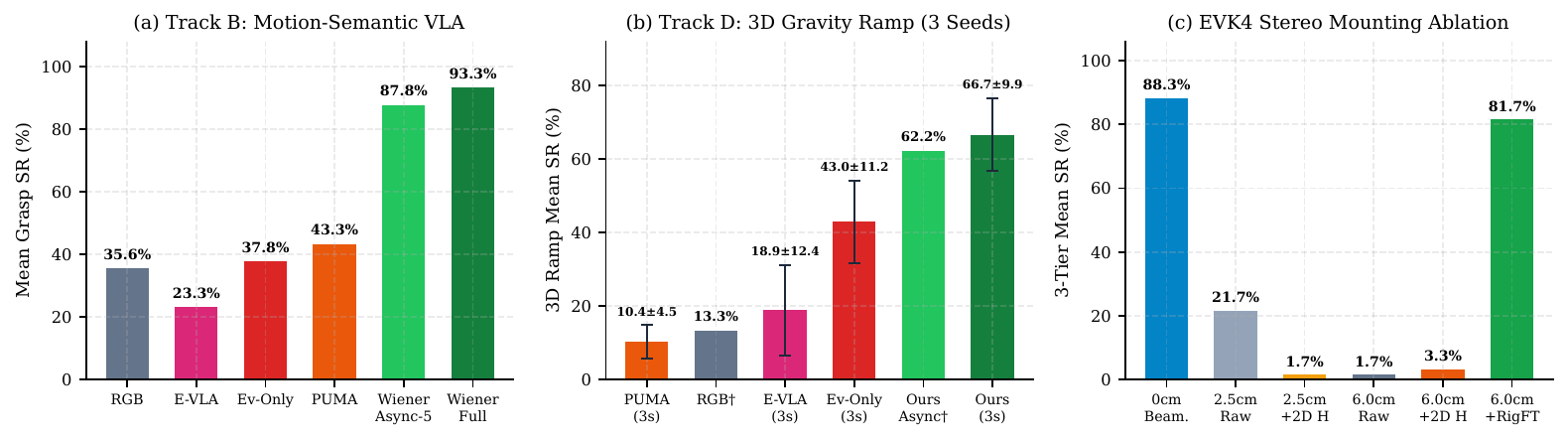}
\caption{\textbf{Track B, Track D (3D Gravity Ramp, 3-Seed Mean$\pm$Std), and Sim-to-Real Stereo Mounting Ablation.} (a) Motion-semantic grounding on identical gray cubes: FlashVLA-Wiener reaches \textbf{93.3\%} SR (Async-5: 87.8\%) vs.\ PUMA's 43.3\%. (b) True 3D gravity-accelerated 10$^\circ$ ramp catching across 3 seeds: FlashVLA-Wiener reaches \textbf{66.7$\pm$9.9\%} (6.4$\times$ PUMA's 10.4$\pm$4.5\%). (c) Uncalibrated 6\,cm stereo collapses to 1.7\% and 2D planar homography fails (3.3\%) due to 3D arm parallax, whereas 135-episode fixed-rig adaptation recovers 81.7\% (92.5\% of beamsplitter).}
\label{fig:BD_stereo}
\end{figure*}

\begin{table}[t]
\centering
\caption{\textbf{Track D: 3D Gravity-Accelerated 10$^\circ$ Ramp (3 Seeds, 90 eps/seed).} $\dagger$ denotes seed~42 diagnostic runs.}
\label{tab:trackD}
\scriptsize
\setlength{\tabcolsep}{3.0pt}
\resizebox{\columnwidth}{!}{%
\begin{tabular}{lccccc}
\toprule
\textbf{Method} & \textbf{D1 Bright} & \textbf{D2 Fast} & \textbf{D3 Dark} & \textbf{3-Tier Avg} & \textbf{$g_{\mathrm{rgb}}$} \\
\midrule
PUMA (25\,Hz) & 6.7$\pm$6.7 & 23.3$\pm$6.7 & 1.1$\pm$1.9 & 10.4$\pm$4.5 & --- \\
RGB-Only$^\dagger$ & 16.7 & 23.3 & 0.0 & 13.3 & --- \\
E-VLA (25\,Hz) & 4.4$\pm$5.1 & 40.0$\pm$28.5 & 12.2$\pm$5.1 & 18.9$\pm$12.4 & --- \\
Event-Only (50\,Hz) & 38.9$\pm$1.9 & 42.2$\pm$16.8 & 47.8$\pm$18.4 & 43.0$\pm$11.2 & --- \\
Ours Async-5$^\dagger$ & 53.3 & 76.7 & 56.7 & 62.2 & 0.99$\to$0.43 \\
\textbf{FlashVLA-Wiener} & \textbf{63.3$\pm$13.3} & \textbf{66.7$\pm$20.3} & \textbf{70.0$\pm$3.3} & \textbf{66.7$\pm$9.9} & \textbf{0.99$\to$0.43} \\
\bottomrule
\end{tabular}
}
\end{table}

On our 3D non-planar $10^\circ$ inclined ramp driven purely by MuJoCo gravity ($140$\,mm continuous vertical drop, zero artificial forces, 90 eval eps/seed $\times$ 3 seeds, Table~\ref{tab:trackD} and Figure~\ref{fig:BD_stereo}b), \textbf{FlashVLA-Wiener} achieves \textbf{66.7$\pm$9.9\%} mean SR (77.8\% on seed~42; D3 Dark: \textbf{70.0$\pm$3.3\%}; Wiener gate $0.99{\pm}0.00 \to 0.43{\pm}0.00$ across all 3 seeds; Async-5: 62.2\%), decisively outperforming Event-Only (43.0$\pm$11.2\%, +23.7\,pts), E-VLA (18.9$\pm$12.4\%, +47.8\,pts), RGB-Only (13.3\%), and PUMA (10.4$\pm$4.5\%, +56.3\,pts; 1.1$\pm$1.9\% in darkness).

\subsection{OOD Generalization, Failure Mode Taxonomy, and Stereo Mounting}

\begin{table}[t]
\centering
\caption{\textbf{Zero-Shot OOD Speed (20 eps), All 3 Unseen Geometries (20 eps), and 60-Ep Failure Taxonomy (Seed 9027).} EVK4 cuts lag (31.7\% $\to$ 1.7\%) and Wiener RGB eliminates slip (28.3\% $\to$ 0.0\%); elongated bars expose an event trail-length boundary.}
\label{tab:ood_fail}
\scriptsize
\setlength{\tabcolsep}{2.2pt}
\resizebox{\columnwidth}{!}{%
\begin{tabular}{lcccccccc}
\toprule
\textbf{Method} & \textbf{0.75} & \textbf{Small} & \textbf{Flat} & \textbf{Tall} & \textbf{Succ.} & \textbf{Lag} & \textbf{Lat-X} & \textbf{Slip} \\
 & \textbf{m/s} & \textbf{Cube} & \textbf{Bar} & \textbf{Prism} & \textbf{(60ep)} & \textbf{Miss} & \textbf{Miss} & \textbf{Drop} \\
\midrule
RGB-Only & 0.0 & 15.0 & 5.0 & 0.0 & 20.0 & 31.7 & 41.7 & 6.7 \\
E-VLA & 0.0 & \textbf{80.0} & 15.0 & \textbf{5.0} & 40.0 & 31.7 & 10.0 & 18.3 \\
Event-Only & 0.0 & 0.0 & 0.0 & 0.0 & 58.3 & \textbf{1.7} & 11.7 & 28.3 \\
PUMA & 0.0 & \textbf{80.0} & \textbf{70.0} & 0.0 & 70.0 & 15.0 & \textbf{5.0} & 10.0 \\
\textbf{FlashVLA} & \textbf{30.0} & 75.0 & 0.0 & \textbf{5.0} & \textbf{93.3} & \textbf{1.7} & \textbf{5.0} & \textbf{0.0} \\
\bottomrule
\end{tabular}
}
\end{table}

Table~\ref{tab:ood_fail} reports all OOD tests and failure modes on 60 unseen episodes (seed~9027). Above the training velocity ceiling ($0.75$\,m/s $> 0.72$\,m/s), only FlashVLA-Wiener catches targets (\textbf{30.0\%} vs.\ 0.0\%). Failure decomposition confirms modality complementarity: 50\,Hz EVK4 cuts lag from 15.0--31.7\% to \textbf{1.7\%}, while Wiener RGB eliminates Event-Only's 28.3\% slip to \textbf{0.0\%}. Conversely, on unseen 84\,mm flat bars (PUMA: 70.0\%) and 72\,mm tall prisms, event trail-vs.-object-length ambiguity limits FlashVLA (0.0\% / 5.0\% vs.\ 75.0\% on small cubes).

\textbf{Sim-to-Real EVK4 Stereo Mounting.} Evaluating a co-located event-anchored checkpoint (luminance-calibrated gate, Figure~\ref{fig:BD_stereo}c, seed~3027) on tripod baselines shows raw 2.5/6.0\,cm offsets collapse SR (88.3\% $\to$ 21.7\%/1.7\%), and 2D tabletop homography (1.1\,ms, 8.6$\times$ lower tabletop L1 error) still fails (1.7\%--3.3\%) due to opposing 3D parallax on the descending arm ($z=0.10$--$0.30$\,m). Fine-tuning on 135 fixed-rig stereo episodes (3.7\,min) recovers \textbf{81.7\%} SR (92.5\% of beamsplitter).

\subsection{Cross-VLM Backbone Generalization (CLIP-ViT-B/16)}

Swapping the entire VLM to \texttt{openai/clip-vit-base-patch16} (dropping \texttt{[CLS]} to retain $14{\times}14$ patches) with \emph{zero} hyperparameter changes confirms backbone generality (Table~\ref{tab:clip_backbone}). Vanilla CLIP RGB-Only (32.0\%, 0.0\% at 0.70\,m/s) and CLIP PUMA (62.7\%, 0.0\% at 0.70\,m/s, 33.3\% at 0.04$\times$) suffer identical blur and dark collapse. Adding FlashVLA-Wiener lifts CLIP to \textbf{93.3\%} avg SR (\textbf{+61.3\,pts} over RGB-Only, \textbf{+30.6\,pts} over PUMA), matches $R^2$ (0.772 vs.\ 0.774), cuts 0.04$\times$ error 5.4$\times$ (33.5 $\to$ \textbf{6.2\,mm}), and reproduces the exact Wiener gate trajectory ($0.99 \to 0.93 \to 0.52 \to 0.38$). At 0.70\,m/s, CLIP trails SigLIP (33.3\% vs.\ 73.3\%, as global \texttt{[CLS]} pretraining yields softer blurred patch features) yet still beats CLIP PUMA by \textbf{+33.3\,pts}, while \textbf{CLIP Async-5} (10\,Hz VLM, 15.0\,ms) reaches \textbf{85.3\%} avg and \textbf{100.0\%} at 0.60\,m/s.

\begin{table}[t]
\centering
\caption{\textbf{Cross-VLM Backbone Generalization on Track~A (1,200 eps, seed~42).} Zero hyperparameter changes transfer FlashVLA from SigLIP-B/16 to CLIP-ViT-B/16 with identical Wiener gate calibration ($0.99 \to 0.38$).}
\label{tab:clip_backbone}
\scriptsize
\setlength{\tabcolsep}{2.4pt}
\resizebox{\columnwidth}{!}{%
\begin{tabular}{llcccccc}
\toprule
\textbf{Backbone} & \textbf{Method} & \textbf{Avg SR} & \textbf{0.60\,m/s} & \textbf{0.70\,m/s} & \textbf{0.04$\times$} & \textbf{$|\text{err}|_{0.04\times}$} & \textbf{$g_{\mathrm{rgb}}$} \\
\midrule
SigLIP-B/16 & RGB-Only (25\,Hz) & 21.3\% & 6.7\% & 0.0\% & 6.7\% & 32.5\,mm & --- \\
SigLIP-B/16 & PUMA (25\,Hz) & 65.3\% & 60.0\% & 6.7\% & 73.3\% & 9.9\,mm & --- \\
SigLIP-B/16 & \textbf{FlashVLA-Wiener} & \textbf{97.3\%} & \textbf{86.7\%} & \textbf{73.3\%} & \textbf{93.3\%} & \textbf{4.4\,mm} & \textbf{0.99$\to$0.39} \\
\midrule
CLIP-ViT-B/16 & RGB-Only (25\,Hz) & 32.0\% & 40.0\% & 0.0\% & 33.3\% & 33.5\,mm & --- \\
CLIP-ViT-B/16 & PUMA (25\,Hz) & 62.7\% & 46.7\% & 0.0\% & 33.3\% & 10.1\,mm & --- \\
CLIP-ViT-B/16 & FlashVLA Async-5 & 85.3\% & \textbf{100.0\%} & 26.7\% & 46.7\% & 6.6\,mm & 0.99$\to$0.39 \\
CLIP-ViT-B/16 & \textbf{FlashVLA-Wiener} & \textbf{93.3\%} & 86.7\% & \textbf{33.3\%} & \textbf{60.0\%} & \textbf{6.2\,mm} & \textbf{0.99$\to$0.38} \\
\bottomrule
\end{tabular}
}
\end{table}

\vspace{-0.4em}
\section{Conclusion and Limitations}
We introduced \textbf{FlashVLA}, showing that high-speed (0.70\,m/s), low-light (0.04$\times$), strobe, and 3D gravity manipulation requires co-designing event sensing, reliability gating, and shortcut-free temporal control. Across four testbeds, three seeds, and two VLM backbones (SigLIP-B/16, CLIP-ViT-B/16), anchoring a 10\,Hz cached VLM onto a 50\,Hz 5-bin event stream via a scene-threshold-free linear-radiance Wiener gate---with causal-shortcut elimination and 3-line Action-Chunk Glide TG-CMR---decisively outperforms RGB, flow, and event-frame VLA baselines.

\textbf{Limitations \& Future Work.} Our evaluation uses a controlled 4-DoF 500\,Hz MuJoCo testbed (2\,ms quantization vs.\ $\mu$s hardware events; three single-object and one dual-object track) rather than open-world 6-DoF scenes; physical FR3 + EVK4 deployment requires validating thermal noise, lens distortion, and Ethernet jitter. Unseen tabletop albedos, near-zero contrast ($|\Delta\log I| < C$), and elongated shapes remain open boundaries for domain randomization and multi-scale encoders.

\section*{Impact Statement}
FlashVLA advances reliable high-speed and low-light robotic manipulation by combining neuromorphic sensing with principled Wiener reliability gating. Positive societal applications include safer industrial sorting, agricultural harvesting, and disaster-response manipulation under poor or flickering illumination. Because our policies operate strictly on low-level kinematic grasping in simulated workspaces without human biometric data, foreseeable privacy or dual-use risks are minimal; physical deployment of high-speed manipulators should follow standard industrial force-torque limits and workspace safety enclosures.

\FloatBarrier
{\footnotesize
\setlength{\bibsep}{2.2pt}
\bibliographystyle{plainnat}
\bibliography{references}
}

\clearpage
\appendix

\section{Full Proofs of Theoretical Results}
\label{app:proofs}

\subsection{Proof of Proposition~\ref{prop:lag} and Extension to 3D Accelerated Motion}
\begin{proof}
Consider a rigid object translating along trajectory $y(s)$ over shutter exposure window $[t - \tau_{\mathrm{exp}}, t]$ with instantaneous speed $v > 0$. Under a linear-radiance global shutter with uniform temporal response $\Pi(s) = \frac{1}{\tau_{\mathrm{exp}}}\mathbf{1}_{[t-\tau_{\mathrm{exp}},\, t]}(s)$, the observed intensity profile is the temporal average:
\begin{equation}
I_{\mathrm{blur}}(\mathbf{u}, t) = \frac{1}{\tau_{\mathrm{exp}}} \int_{t-\tau_{\mathrm{exp}}}^{t} I_{\mathrm{sharp}}(\mathbf{u} - \dot{\mathbf{u}}(s - t), s)\,ds.
\end{equation}
For constant velocity $y(s) = y(t) - v(t - s)$, the optical centroid of the motion-blurred streak lies at the midpoint of the exposure interval:
\begin{equation}
\bar{y}_{\mathrm{rgb}}(t) = \frac{1}{\tau_{\mathrm{exp}}}\int_{t-\tau_{\mathrm{exp}}}^{t} \bigl(y(t) - v(t-s)\bigr)\,ds = y(t) - \frac{1}{2}v\tau_{\mathrm{exp}}.
\end{equation}
Because frame-based policies receive fresh observations only at period $\Delta t_{\mathrm{rgb}}$ (e.g., $40$\,ms at $25$\,Hz), open-loop object motion between frame arrival at $t_k$ and the next update $t_k + \Delta t_{\mathrm{rgb}}$ adds worst-case staleness $v\Delta t_{\mathrm{rgb}}$. In addition, shutter blur spreads edge energy over length $v\tau_{\mathrm{exp}}$, adding non-negative centroid localization variance $\sigma_{\mathrm{blur}}(v, \tau_{\mathrm{exp}}) \ge 0$. Thus, the worst-case pre-interception longitudinal lag satisfies:
\begin{equation}
\Delta y_{\mathrm{rgb}} = \frac{1}{2}v\tau_{\mathrm{exp}} + v\Delta t_{\mathrm{rgb}} + \sigma_{\mathrm{blur}} \ge v\left(\frac{\tau_{\mathrm{exp}}}{2} + \Delta t_{\mathrm{rgb}}\right).
\end{equation}
For an asynchronous event camera accumulating a $B$-bin voxel grid over control window $[t-\Delta t_{\mathrm{ev}}, t]$ ($\Delta t_{\mathrm{ev}} = 20$\,ms, $B=5$), each temporal bin spans $\delta t = \Delta t_{\mathrm{ev}}/B = 4$\,ms. The final bin $[t - \delta t, t]$ localizes the leading/trailing object contour to midpoint lag $\frac{1}{2}v\delta t = \frac{v\Delta t_{\mathrm{ev}}}{2B}$, yielding total worst-case pre-update displacement:
\begin{equation}
\Delta y_{\mathrm{ev}} = v\left(\frac{\Delta t_{\mathrm{ev}}}{2B} + \Delta t_{\mathrm{ev}}\right).
\end{equation}
\textbf{Extension to 3D Gravity-Accelerated Ramps (Track~D).} On a $10^\circ$ inclined ramp with Coulomb friction $\mu = 0.10$, the object undergoes continuous tangential acceleration $a = g(\sin\theta - \mu\cos\theta) \approx 0.74\,\mathrm{m/s}^2$. Integrating $y(s) = y(t) - v(t-s) + \frac{1}{2}a(t-s)^2$ adds a quadratic acceleration lag term $\frac{1}{2}a(\Delta t)^2$ to open-loop staleness and $\frac{1}{6}a\tau_{\mathrm{exp}}^2$ to shutter midpoint shift. Because $(\Delta t_{\mathrm{rgb}} / \Delta t_{\mathrm{ev}})^2 = (40/20)^2 = 4$, a $25$\,Hz RGB policy suffers $4\times$ larger quadratic acceleration error than a $50$\,Hz event policy, compounding with simultaneous vertical Z-drop ($a_z = a\sin\theta$) to explain the sharp Track~D gap (FlashVLA $66.7{\pm}9.9\%$ vs.\ PUMA $10.4{\pm}4.5\%$).
\end{proof}

\subsection{Proof of Theorem~\ref{thm:wiener} and Suboptimality of Symmetric Convex Gating}
\begin{proof}
Let $\mathbf{z} \in \mathbb{R}^d$ be zero-mean with isotropic signal power $\mathbb{E}[\mathbf{z}\mathbf{z}^\top] = \sigma_s^2\mathbf{I}_d$. Assume independent zero-mean observation noises $\boldsymbol{\epsilon}_{\mathrm{ev}} \sim (0, \sigma_{\mathrm{ev}}^2\mathbf{I}_d)$ and $\boldsymbol{\epsilon}_{\mathrm{rgb}}(L) \sim (0, \sigma_{\mathrm{rgb}}^2(L)\mathbf{I}_d)$ with linear-irradiance readout scaling $\sigma_{\mathrm{rgb}}^2(L) = \sigma_0^2 / L^2$ under illumination $L \in (0, 1]$ (corresponding to fixed CMOS readout noise $\sigma_0$ amplified by exposure gain $1/L$ after normalization).

\textbf{Part 1 (Divergence of Ungated Fusion).} For any fixed linear fusion $\hat{\mathbf{z}}_{\mathrm{ungated}} = \mathbf{W}_{\mathrm{ev}}\mathbf{F}_{\mathrm{ev}} + \mathbf{W}_{\mathrm{rgb}}\mathbf{F}_{\mathrm{rgb}}$, expanding the expected squared error yields:
\begin{align}
\mathbb{E}\|\hat{\mathbf{z}}_{\mathrm{ungated}} - \mathbf{z}\|^2
&= \sigma_s^2\|\mathbf{W}_{\mathrm{ev}} + \mathbf{W}_{\mathrm{rgb}} - \mathbf{I}\|_F^2 \nonumber \\
&\quad + \sigma_{\mathrm{ev}}^2\|\mathbf{W}_{\mathrm{ev}}\|_F^2 + \frac{\sigma_0^2}{L^2}\|\mathbf{W}_{\mathrm{rgb}}\|_F^2.
\end{align}
Since all three terms are non-negative, whenever $\|\mathbf{W}_{\mathrm{rgb}}\|_F > 0$,
\begin{equation}
\mathbb{E}\|\hat{\mathbf{z}}_{\mathrm{ungated}} - \mathbf{z}\|^2 \ge \frac{\sigma_0^2 \|\mathbf{W}_{\mathrm{rgb}}\|_F^2}{L^2} = \Omega\!\left(\frac{1}{L^2}\right) \xrightarrow{L \to 0^+} \infty.
\end{equation}

\textbf{Part 2 (Uniform Variance Bound and MMSE Optimality of Event-Anchored Wiener Fusion).} Consider Event-Anchored Residual Fusion $\mathbf{F}_{\mathrm{fused}} = \mathbf{F}_{\mathrm{ev}} + g(L)\mathbf{F}_{\mathrm{rgb}}$ with Wiener reliability weight:
\begin{equation}
g^{\star}(L) = \frac{\sigma_s^2}{\sigma_s^2 + \sigma_{\mathrm{rgb}}^2(L)} = \frac{L^2 \sigma_s^2}{L^2 \sigma_s^2 + \sigma_0^2} \in (0, 1).
\end{equation}
The noise vector of the fused representation is $\boldsymbol{\eta}(L) = \boldsymbol{\epsilon}_{\mathrm{ev}} + g^{\star}(L)\boldsymbol{\epsilon}_{\mathrm{rgb}}(L)$, whose per-dimension noise variance satisfies:
\begin{align}
\sigma_{\eta}^2(L) &= \sigma_{\mathrm{ev}}^2 + \bigl(g^{\star}(L)\bigr)^2 \frac{\sigma_0^2}{L^2}
= \sigma_{\mathrm{ev}}^2 + \sigma_s^2 \frac{L^2 \sigma_s^2 \sigma_0^2}{(L^2 \sigma_s^2 + \sigma_0^2)^2} \nonumber \\
&\le \sigma_{\mathrm{ev}}^2 + \frac{\sigma_s^2}{4}, \qquad \forall L \in (0, 1],
\end{align}
where the inequality applies AM-GM to $u = L^2\sigma_s^2$ and $v = \sigma_0^2$: $uv / (u+v)^2 \le \frac{1}{4}$. Moreover, as $L \to 0^+$, $g^{\star}(L) = \mathcal{O}(L^2)$ and $\sigma_{\eta}^2(L) \to \sigma_{\mathrm{ev}}^2$, smoothly recovering the uncorrupted HDR event representation without noise blow-up. For the corresponding unbiased normalized estimator $\hat{\mathbf{z}}(L) = \frac{\mathbf{F}_{\mathrm{ev}} + g^{\star}(L)\mathbf{F}_{\mathrm{rgb}}}{1 + g^{\star}(L)}$, its per-dimension variance satisfies:
\begin{equation}
\operatorname{Var}(\hat{\mathbf{z}}(L)) = \frac{\sigma_{\mathrm{ev}}^2 + g^{\star}(L)^2 \sigma_{\mathrm{rgb}}^2(L)}{(1 + g^{\star}(L))^2} \le \sigma_{\eta}^2(L) \le \sigma_{\mathrm{ev}}^2 + \frac{\sigma_s^2}{4},
\end{equation}
which at bright illumination ($L=1$) is strictly smaller than $\sigma_{\mathrm{ev}}^2$ whenever $g^{\star}(1)^2 \sigma_{\mathrm{rgb}}^2(1) < (2g^{\star}(1) + g^{\star}(1)^2)\sigma_{\mathrm{ev}}^2$, i.e., $\sigma_{\mathrm{rgb}}^2(1) < (2/g^{\star}(1) + 1)\sigma_{\mathrm{ev}}^2$. Furthermore, optimizing over $g(L) \ge 0$ yields the exact inverse-variance precision ratio $g_{\mathrm{opt}}(L) = \sigma_{\mathrm{ev}}^2 / \sigma_{\mathrm{rgb}}^2(L) = (\sigma_{\mathrm{ev}}^2 / \sigma_0^2)L^2 = \mathcal{O}(L^2)$---sharing the identical quadratic $\mathcal{O}(L^2)$ dark-decay scaling as $g^{\star}(L)$---and attaining the Bayes-optimal MMSE variance $\frac{\sigma_{\mathrm{ev}}^2\sigma_{\mathrm{rgb}}^2(L)}{\sigma_{\mathrm{ev}}^2+\sigma_{\mathrm{rgb}}^2(L)} < \min(\sigma_{\mathrm{ev}}^2, \sigma_{\mathrm{rgb}}^2(L))$.

\textbf{Remark (Suboptimality of Symmetric Convex Gating under Motion Blur).} Under symmetric convex gating $\mathbf{F}_{\mathrm{sym}} = (1 - g)\mathbf{F}_{\mathrm{ev}} + g\mathbf{F}_{\mathrm{rgb}}$, bright scenes drive $g(1) \to 1$, forcing $(1 - g)\mathbf{F}_{\mathrm{ev}} \to \mathbf{0}$. When an object translates rapidly in bright light ($v = 0.60$--$0.70$\,m/s, $L=1$), RGB suffers large shutter-blur localization variance $\sigma_{\mathrm{blur}}^2 \gg \sigma_{\mathrm{ev}}^2$ despite high photometric SNR; attenuating $\mathbf{F}_{\mathrm{ev}}$ discards microsecond velocity cues precisely when they are needed most. Event-Anchored Residual Fusion preserves $\mathbf{F}_{\mathrm{ev}}$ at unit gain for all $g \in [0, 1]$, directly explaining our empirical +9.3\,pt gain over symmetric gating (Table~\ref{tab:ablation}).
\end{proof}

\section{Algorithmic Specifications}
\label{app:algos}

Algorithm~\ref{alg:wiener} details our scene-threshold-free linear-radiance Immerkaer-Wiener reliability estimator, and Algorithm~\ref{alg:async_tgcmr} summarizes the asynchronous dual-rate control loop ($K=5$) integrated with 3-line Action-Chunk Glide TG-CMR.

\begin{algorithm}[t]
\caption{Linear-Radiance Immerkaer-Wiener Reliability Estimation}
\label{alg:wiener}
\begin{algorithmic}[1]
\REQUIRE sRGB frame $I_{\mathrm{sRGB}} \in [0,1]^{3\times H\times W}$, target grid $S{=}14$, $\varepsilon{=}10^{-7}$
\STATE Invert sRGB gamma into linear irradiance: $I_{\mathrm{lin}} \leftarrow \mathrm{clamp}(I_{\mathrm{sRGB}}, 0, 1)^{2.2}$
\STATE Compute Rec.709 linear luminance: $Y_{\mathrm{lin}} \leftarrow 0.2126 R_{\mathrm{lin}} + 0.7152 G_{\mathrm{lin}} + 0.0722 B_{\mathrm{lin}}$
\STATE Convolve with unit-gain zero-DC Immerkaer kernel $\mathbf{K}_{\mathrm{noise}}$: $R \leftarrow |\mathbf{K}_{\mathrm{noise}} * Y_{\mathrm{lin}}|$
\STATE Estimate global noise variance via 80th percentile: $\hat{\sigma}_n^2 \leftarrow \bigl(Q_{0.80}(R) / 1.28155\bigr)^2$
\STATE Compute $5\times 5$ low-pass luminance $\bar{Y}_{\mathrm{lin}} \leftarrow \mathrm{AvgPool}_{5\times 5}(Y_{\mathrm{lin}})$
\STATE Compute local $9\times 9$ variance map $V \leftarrow \mathrm{AvgPool}_{9\times 9}(\bar{Y}_{\mathrm{lin}}^2) - \bigl(\mathrm{AvgPool}_{9\times 9}(\bar{Y}_{\mathrm{lin}})\bigr)^2$
\STATE Downsample to $S\times S$ and subtract filtered noise floor: $\hat{\sigma}_s^2 \leftarrow [\mathrm{AvgPool}_{\to S}(V) - \hat{\sigma}_n^2/25]_+$
\STATE Compute spatial Wiener reliability map: $W(u,v) \leftarrow \hat{\sigma}_s^2(u,v) / (\hat{\sigma}_s^2(u,v) + \hat{\sigma}_n^2 + \varepsilon)$
\STATE Compute active-region global target using top-25\% patches $\mathcal{T}_{25}$:
\STATE \quad $\bar{\sigma}_{s,\mathrm{top}}^2 \leftarrow \frac{1}{|\mathcal{T}_{25}|}\sum_{(u,v)\in \mathcal{T}_{25}} \hat{\sigma}_s^2(u,v)$
\STATE \quad $g_{\mathrm{Wiener}}^{\star} \leftarrow \bar{\sigma}_{s,\mathrm{top}}^2 / (\bar{\sigma}_{s,\mathrm{top}}^2 + \hat{\sigma}_n^2 + \varepsilon)$
\RETURN Spatial map $W \in [0,1]^{1\times S\times S}$, calibration target $g_{\mathrm{Wiener}}^{\star} \in [0,1]$
\end{algorithmic}
\end{algorithm}

\begin{algorithm}[t]
\caption{Asynchronous Dual-Rate Inference ($K{=}5$) \& Action-Chunk Glide TG-CMR}
\label{alg:async_tgcmr}
\begin{algorithmic}[1]
\REQUIRE Language prompt $\ell$, cache interval $K{=}5$, flood threshold $\theta_{\mathrm{cmr}}{=}0.20$, ensemble decay $\beta{=}0.65$
\STATE Initialize VLM cache $\mathcal{C} \leftarrow \emptyset$, chunk buffer $\mathcal{B} \leftarrow \emptyset$, text embedding $\mathbf{e}_\ell \leftarrow \mathrm{SigLIP\_Text}(\ell)$
\FOR{control step $t = 0, 1, \dots, T_{\max}-1$ at $50$\,Hz ($20$\,ms)}
  \STATE Observe latest RGB $I_t$ (updated at $25$\,Hz), 5-bin event voxel $E_t \in \mathbb{R}^{10\times 256\times 256}$, proprioception $q_t$
  \STATE Compute per-bin active fraction: $f_{\max} \leftarrow \max_{b\in\{1..10\}} \mathrm{mean}(\mathbf{1}[E_t[b] > 0.20])$
  \IF{$f_{\max} > \theta_{\mathrm{cmr}}$ \textbf{and} $|\mathcal{B}| > 0$}
    \STATE \COMMENT{\textbf{Action-Chunk Glide TG-CMR:} skip flooded $20$\,ms replan}
    \STATE Glide along existing buffered action chunks $\mathcal{B}$ at index $\Delta t$
  \ELSE
    \IF{$t \bmod K == 0$ \textbf{or} $\mathcal{C} == \emptyset$}
      \STATE $(W_t, \_) \leftarrow \mathrm{WienerEstimator}(I_t)$; $\mathbf{Q}_t \leftarrow [W_t, 4|\nabla Y_t|, 3\sigma_{\mathrm{loc}}(I_t)]$
      \STATE $\mathbf{F}_{\mathrm{rgb}} \leftarrow \mathrm{SigLIP\_Vision}(I_t) \oplus \mathrm{FineRGBStem}(I_t)$
      \STATE Update cache $\mathcal{C} \leftarrow (\mathbf{F}_{\mathrm{rgb}}, \mathbf{Q}_t, \mathbf{e}_\ell)$
    \ENDIF
    \STATE $\mathbf{F}_{\mathrm{ev}} \leftarrow \mathrm{EvEnc5Bin}(E_t)$ \COMMENT{Always fresh 50\,Hz}
    \STATE $\mathbf{F}_{\mathrm{fused}}, g_{\mathrm{rgb}} \leftarrow \mathrm{RelGateFuse}(\mathbf{F}_{\mathrm{rgb}}, \mathbf{F}_{\mathrm{ev}}, \mathbf{Q}_t)$
    \STATE $\hat{\mathbf{a}}_{t:t+23} \leftarrow \mathrm{FlowODE}_6(\mathbf{F}_{\mathrm{fused}}, \mathbf{e}_\ell, q_t)$ \COMMENT{4-sample mean}
    \STATE Push $\hat{\mathbf{a}}_{t:t+23}$ into temporal buffer $\mathcal{B}$ (max length 4)
  \ENDIF
  \STATE Execute exponentially weighted action $\mathbf{a}_t = \sum_{j} w_j \mathcal{B}_j[t - t_j]$ ($w_j \propto \exp(-\beta j)$)
\ENDFOR
\end{algorithmic}
\end{algorithm}

\section{Architecture, Parameter Counts, and Hyperparameters}
\label{app:arch}

Table~\ref{tab:hyperparams} lists all architectural specifications, parameter counts, data augmentation distributions, and optimization hyperparameters used identically across all tracks and baselines. All experiments execute on a single NVIDIA RTX 4090 GPU (48\,GB VRAM) with PyTorch mixed precision (\texttt{bfloat16}) and pre-built memory-mapped datasets for zero-RAM-overhead streaming.

\begin{table}[t]
\centering
\caption{\textbf{Complete FlashVLA-Wiener Architecture \& Training Hyperparameters.}}
\label{tab:hyperparams}
\scriptsize
\setlength{\tabcolsep}{3.5pt}
\resizebox{\columnwidth}{!}{%
\begin{tabular}{ll}
\toprule
\textbf{Component / Hyperparameter} & \textbf{Specification / Value} \\
\midrule
Vision-Language Backbone & \texttt{google/siglip-base-patch16-224} \\
Vision Fine-Tuning Scope & Last 2 transformer blocks unfrozen \\
Text Encoder & Frozen SigLIP-B/16 text tower \\
Total / Trainable Parameters & 224.95\,M total / 35.97\,M trainable \\
\quad Unfrozen SigLIP Vision Params & 14.18\,M (LR $= 3.0\times 10^{-5}$) \\
\quad Event + Fusion + Expert Params & 21.79\,M (LR $= 3.0\times 10^{-4}$) \\
Spatial Token Alignment Grid & $14 \times 14$ ($196$ patches, $d_{\mathrm{map}}{=}256$) \\
Event Voxel Representation & $10 \times 256 \times 256$ ($2\times$ pooled to $128^2$, 5 bins $\times$ 2 pol) \\
Language-FiLM Spatial Readout & 2 FiLM ResBlocks + $K_{\mathrm{kp}}{=}32$ Soft-Argmax \\
Action Expert Transformer & 4 layers, $d_{\mathrm{model}}{=}384$, 6 heads, dropout $0.05$ \\
Action Chunk & $H{=}24$ steps ($480$\,ms), 4-DoF absolute $[x,y,z,\mathrm{grip}]$ \\
Flow Matching Train / Infer & $\tau{\sim}\mathrm{Beta}(1.5,1.0)$; 6 Euler ODE steps, 4-sample mean \\
Temporal Ensembling & Exponential weights $\exp(-0.65 j)$, buffer size 4 \\
Proprioception Anti-Shortcut & Time-only AdaLN, no $\dot{x}_{\mathrm{ee}}$, 50\% drop, $\sigma{=}25$\,mm \\
Asymmetric RGB Degrad. Aug. & 15\% dim $\mathcal{U}(0.02,0.12){+}\mathcal{N}(0,0.03^2)$; 15\% zero \\
Wiener Calibration Loss Weight & $\lambda_g = 0.08$ (zero privileged labels) \\
Optimizer \& Schedule & AdamW ($\mathrm{wd}{=}10^{-4}$), Cosine ($\eta_{\min}{=}10^{-5}$) \\
Batch Size / Epochs / Grad Clip & $B{=}64$ / 20 epochs / $\ell_2$ clip $1.0$ \\
RTX 4090 Wall-Clock Time & 42.8\,min (Track~A), 40.7\,min (Track~D), 3.7\,min (Stereo FT) \\
\bottomrule
\end{tabular}
}
\end{table}

\section{500\,Hz Sensor Modeling \& Four-Track Benchmark Specifications}
\label{app:sim}

\subsection{Linear-Domain Shutter Blur \& Prophesee EVK4 Event Physics}
To accurately reproduce high-speed blur and HDR contrast without synthetic approximations, MuJoCo physics and OpenGL/EGL offscreen rendering execute at $500$\,Hz ($2$\,ms per subframe, 10 subframes per $50$\,Hz control step):
\begin{enumerate}
  \item \textbf{25\,Hz Frame RGB Sensor}: Maintains a rolling 16-subframe ($32$\,ms) linear-irradiance ring buffer. At each $25$\,Hz frame boundary, the linear irradiance frames are averaged, scaled by illumination factor $L \in [0.04, 1.00]$, corrupted with additive Gaussian CMOS readout noise $\epsilon_{\mathrm{read}} \sim \mathcal{N}(0, 0.015^2)$, clamped to $[0, 1]$, and gamma-encoded via $I_{\mathrm{sRGB}} = I_{\mathrm{lin}}^{1/2.2}$.
  \item \textbf{50\,Hz Prophesee EVK4 Event Sensor}: For every consecutive $2$\,ms rendered subframe pair $(t - \delta t, t)$, Rec.709 luminance $Y(\mathbf{u},t) \in [0,1]$ is scaled by $L$ and converted to per-pixel log-intensity change:
  \begin{align}
  \Delta \mathcal{L}(\mathbf{u}, t) &= \log\bigl(L Y(\mathbf{u}, t) + \epsilon\bigr) \nonumber \\
  &\quad - \log\bigl(L Y(\mathbf{u}, t_{\mathrm{ref}}(\mathbf{u})) + \epsilon\bigr),
  \end{align}
  with $\epsilon = 0.008$ (yielding $>120$\,dB dynamic range down to $0.04\times$ illumination). Positive/negative spikes fire whenever $|\Delta \mathcal{L}| \ge C_{\pm}(\mathbf{u})$ with pixel-wise threshold mismatch $C_{\pm} \sim \mathcal{N}(0.20, 0.02^2)$, subject to a $0.8$\,ms refractory period and $0.3$\,Hz/px dark background activity. Events over each $20$\,ms window are accumulated into a polarity-separated 5-bin voxel grid $E_t \in \mathbb{R}^{10 \times 256 \times 256}$ (4\,ms per bin, max-pooled to $128^2$ at the encoder stem).
\end{enumerate}

\subsection{Four-Track Benchmark Summary}
Table~\ref{tab:datasets} summarizes the four evaluation tracks and fixed-rig stereo dataset. All demonstrations are collected by a closed-loop privileged expert; only successful episodes are stored.

\begin{table*}[t]
\centering
\caption{\textbf{Summary of the Four-Track Dynamic Event-VLA Benchmark and Sim-to-Real Stereo Dataset.}}
\label{tab:datasets}
\scriptsize
\setlength{\tabcolsep}{4.5pt}
\resizebox{\textwidth}{!}{%
\begin{tabular}{lcccccl}
\toprule
\textbf{Track / Dataset} & \textbf{Eps} & \textbf{Steps} & \textbf{Hz (Ctrl/Sub)} & \textbf{Speed (m/s)} & \textbf{Illumination} & \textbf{Key Physical Challenge} \\
\midrule
Track~A (\texttt{trackA\_50hz\_1200}) & 1,200 & 82,649 & 50 / 500 & 0.15--0.72 & $0.05\times$--$1.0\times$ & High-speed 32\,ms blur + dark curved accel. \\
Track~B (\texttt{trackB\_50hz\_800}) & 800 & 54,104 & 50 / 500 & 0.14--0.64 & $0.05\times$--$1.0\times$ & 2 identical gray cubes; speed/dir language binding \\
Track~C (Zero-Shot Eval Only) & 75/model & --- & 50 / 500 & 0.45 & $0.04\times \leftrightarrow 1.0\times$ & Mid-episode blackout, 6.25\,Hz strobe, dark-to-flash \\
Track~D (\texttt{trackD\_3d\_ramp\_800}) & 800 & 78,088 & 50 / 500 & 0.10--0.72 & $0.05\times$--$1.0\times$ & Pure 3D gravity ($10^\circ$ ramp, 140\,mm Z-drop) \\
Stereo Rig (\texttt{trackA\_stereo6cm\_150}) & 150 & 10,320 & 50 / 500 & 0.15--0.72 & $0.05\times$--$1.0\times$ & 6.0\,cm lateral tripod EVK4 stereo parallax \\
\bottomrule
\end{tabular}
}
\end{table*}

\section{Per-Seed Breakdown \& Extended Empirical Analysis}
\label{app:extended}

\subsection{Complete Per-Seed Breakdown (Tracks A and D)}
To ensure full statistical transparency, Table~\ref{tab:per_seed} reports individual closed-loop success rates for every training seed ($\{42, 123, 2027\}$) across all multi-seed Track~A and Track~D models. FlashVLA-Wiener outperforms every baseline on every single seed across both tracks.

\begin{table*}[t]
\centering
\caption{\textbf{Complete Per-Seed Closed-Loop Grasp Success Breakdown (Seeds 42, 123, 2027).} Sample standard deviation ($\mathrm{ddof}{=}1$) is used for all summary statistics in the main paper.}
\label{tab:per_seed}
\scriptsize
\setlength{\tabcolsep}{4.2pt}
\resizebox{\textwidth}{!}{%
\begin{tabular}{llcccccc}
\toprule
\textbf{Track} & \textbf{Method} & \textbf{Seed 42 Avg} & \textbf{Seed 123 Avg} & \textbf{Seed 2027 Avg} & \textbf{Mean$\pm$Std} & \textbf{0.70\,m/s (s42/s123/s2027)} & \textbf{0.04$\times$ Dark (s42/s123/s2027)} \\
\midrule
Track~A & RGB-Only (25\,Hz) & 21.3\% & 46.7\% & 36.0\% & 34.7$\pm$12.7\% & 0.0 / 0.0 / 0.0\% & 6.7 / 33.3 / 13.3\% \\
Track~A & E-VLA Adapter (25\,Hz) & 46.7\% & 0.0\% & 0.0\% & 15.6$\pm$26.9\% & 0.0 / 0.0 / 0.0\% & 80.0 / 0.0 / 0.0\% \\
Track~A & PUMA RGB+Flow (25\,Hz) & 65.3\% & 28.0\% & 66.7\% & 53.3$\pm$21.9\% & 6.7 / 0.0 / 6.7\% & 73.3 / 13.3 / 40.0\% \\
Track~A & Event-Only (50\,Hz) & 58.7\% & 70.7\% & 69.3\% & 66.2$\pm$6.6\% & 0.0 / 46.7 / 26.7\% & 53.3 / 53.3 / 46.7\% \\
Track~A & No-Gate + FairAug (50\,Hz) & 92.0\% & 92.0\% & 82.7\% & 88.9$\pm$5.4\% & 73.3 / 66.7 / 60.0\% & \textbf{73.3 / 80.0 / 86.7\%} \\
Track~A & \textbf{FlashVLA-Wiener (50\,Hz)} & \textbf{97.3\%} & \textbf{96.0\%} & \textbf{84.0\%} & \textbf{92.4$\pm$7.3\%} & \textbf{73.3 / 73.3 / 86.7\%} & 93.3 / 66.7 / 60.0\% \\
\midrule
\textbf{Track} & \textbf{Method} & \textbf{Seed 42 Avg} & \textbf{Seed 123 Avg} & \textbf{Seed 2027 Avg} & \textbf{Mean$\pm$Std} & \textbf{D2 Fast (s42/s123/s2027)} & \textbf{D3 Dark (s42/s123/s2027)} \\
\midrule
Track~D & PUMA RGB+Flow (25\,Hz) & 7.8\% & 15.6\% & 7.8\% & 10.4$\pm$4.5\% & 16.7 / 30.0 / 23.3\% & 0.0 / 3.3 / 0.0\% \\
Track~D & E-VLA Adapter (25\,Hz) & 21.1\% & 30.0\% & 5.6\% & 18.9$\pm$12.4\% & 43.3 / 66.7 / 10.0\% & 16.7 / 13.3 / 6.7\% \\
Track~D & Event-Only (50\,Hz) & 31.1\% & 53.3\% & 44.4\% & 43.0$\pm$11.2\% & 26.7 / 60.0 / 40.0\% & 26.7 / 60.0 / 56.7\% \\
Track~D & \textbf{FlashVLA-Wiener (50\,Hz)} & \textbf{77.8\%} & \textbf{63.3\%} & \textbf{58.9\%} & \textbf{66.7$\pm$9.9\%} & \textbf{90.0 / 53.3 / 56.7\%} & \textbf{66.7 / 73.3 / 70.0\%} \\
\bottomrule
\end{tabular}
}
\end{table*}

\subsection{Complete Track C Lighting Shock \& TG-CMR Ablation}
Table~\ref{tab:trackC_full} presents the complete 3-protocol zero-shot Track~C evaluation ($v=0.45$\,m/s, 25 eps/protocol): \texttt{C1} mid-episode bright-to-blackout ($1.00\times \to 0.04\times$ at $t=0.36$\,s), \texttt{C2} periodic $6.25$\,Hz strobe ($1.00\times \leftrightarrow 0.04\times$ every 4 steps), and \texttt{C3} dark-to-flash ($0.04\times \to 1.00\times$ at $t=0.36$\,s). Comparing two TG-CMR implementations confirms that \textbf{Action-Chunk Glide TG-CMR} (92.0\% strobe SR, 7.1\,mm error; 100.0\% flash SR; 76.0\% 3-protocol avg) decisively beats \textbf{Stale-Voxel Hold TG-CMR} (68.0\% strobe SR, 8.7\,mm error) because gliding along the buffered 480\,ms trajectory avoids feeding a 20\,ms-stale object position back into the policy. Detected shock frames exhibit 0.970--0.978 global polarity coherence, physically separating illumination floods from bipolar moving edges. Note also that at moderate speed ($0.45$\,m/s), E-VLA's 25\,Hz RGB-anchored adapter partially buffers single-step blackout transients (C1: 84.0\%), yet FlashVLA + Action-Chunk Glide surpasses it on strobe (+16.0\,pts), dark-to-flash (+36.0\,pts), and overall 3-protocol mean (76.0\% vs.\ 74.7\%) while maintaining 77.8\% vs.\ 0.0\% at $0.70$\,m/s.

\begin{table}[t]
\centering
\caption{\textbf{Complete Track C Zero-Shot Lighting Shock Results (25 eps/protocol, $v=0.45$\,m/s, seed~6027).}}
\label{tab:trackC_full}
\scriptsize
\setlength{\tabcolsep}{3.0pt}
\resizebox{\columnwidth}{!}{%
\begin{tabular}{lcccc}
\toprule
\textbf{Method} & \textbf{C1 Blackout} & \textbf{C2 Strobe} & \textbf{C3 Flash} & \textbf{Avg SR} \\
\midrule
Event-Only (50\,Hz) & 0.0\% & 0.0\% & 4.0\% & 1.3\% \\
RGB-Only (25\,Hz) & 8.0\% & 20.0\% & 28.0\% & 18.7\% \\
RGB-History $K{=}3$ (25\,Hz) & 20.0\% & 40.0\% & 40.0\% & 33.3\% \\
No-Gate Fusion (50\,Hz) & 60.0\% & 0.0\% & 52.0\% & 37.3\% \\
PUMA RGB+Flow (25\,Hz) & 48.0\% & 0.0\% & 76.0\% & 41.3\% \\
E-VLA Adapter (25\,Hz) & \textbf{84.0\%} & 76.0\% & 64.0\% & 74.7\% \\
\midrule
FlashVLA-Wiener (No CMR) & 12.0\% & 0.0\% & 76.0\% & 29.3\% \\
FlashVLA + Stale-Voxel CMR & 36.0\% & 68.0\% & \textbf{100.0\%} & 68.0\% \\
\textbf{FlashVLA + Chunk-Glide CMR} & 36.0\% & \textbf{92.0\%} & \textbf{100.0\%} & \textbf{76.0\%} \\
\bottomrule
\end{tabular}
}
\end{table}

\subsection{Asynchronous Dual-Rate Pareto Table}
Table~\ref{tab:async_pareto} gives the exact numbers underlying Figure~\ref{fig:async_trackC}a evaluated directly on the \textbf{FlashVLA-Wiener} checkpoint. Caching SigLIP-B/16 every $K=2$ steps ($25$\,Hz VLM, $-50\%$ VLM compute) retains 94.7\% avg SR (vs.\ 96.0\% at $K=1$), and $K=5$ ($10$\,Hz VLM, $-80\%$ VLM compute) cuts mean inference latency from $18.0$\,ms to $15.6$\,ms while maintaining 84.0\% SR on this sweep (89.3\% on the full Table~\ref{tab:trackA} sweep).

\begin{table}[t]
\centering
\caption{\textbf{Asynchronous VLM Cache Pareto Sweep on FlashVLA-Wiener (Track~A, 25 eps/tier, seed~2026).}}
\label{tab:async_pareto}
\scriptsize
\setlength{\tabcolsep}{3.4pt}
\resizebox{\columnwidth}{!}{%
\begin{tabular}{cccccc}
\toprule
\textbf{$K$} & \textbf{VLM Rate} & \textbf{VLM Saved} & \textbf{T1 / T2 / T3 (\%)} & \textbf{Avg SR} & \textbf{Latency} \\
\midrule
1 & 50.0\,Hz & 0\% & 100 / 88 / 100 & \textbf{96.0\%} & 18.0\,ms \\
2 & 25.0\,Hz & 50\% & 100 / 84 / 100 & 94.7\% & 16.7\,ms \\
\textbf{5} & \textbf{10.0\,Hz} & \textbf{80\%} & \textbf{88 / 84 / 80} & \textbf{84.0\%} & \textbf{15.6\,ms} \\
10 & 5.0\,Hz & 90\% & 56 / 40 / 64 & 53.3\% & 14.7\,ms \\
20 & 2.5\,Hz & 95\% & 4 / 0 / 20 & 8.0\% & 14.0\,ms \\
\bottomrule
\end{tabular}
}
\end{table}

\subsection{OOD Physical Boundaries: Tabletop Albedo \& Elongated Geometry}
Evaluating zero-shot under unseen tabletop albedos ($0.42$ mid-wood and $0.78$ bright white vs.\ $0.06$ dark-matte training table) reveals two distinct effects: (i) the linear-radiance Wiener gate remains smoothly monotonic across all unseen albedos ($0.98 \to 0.87 \to 0.56 \to 0.42$ on mid-wood and $0.97 \to 0.85 \to 0.67 \to 0.51$ on bright white vs.\ $0.99 \to 0.78 \to 0.46 \to 0.39$ on dark matte), whereas the legacy luminance threshold collapses abruptly below $0.20\times$ ($0.15$--$0.25$); and (ii) end-to-end zero-shot grasping fails (0.0\% SR) on \emph{both} unseen tabletops for two complementary reasons---on mid-wood ($0.42$), training exclusively on a fixed dark-matte table leaves visual RGB/event features out-of-distribution (136.8\,mm error despite ample contrast $|\log(0.85/0.42)|{=}0.70$), while on bright white ($0.78$), object-to-tabletop log-contrast $|\log(0.85/0.78)| = 0.086 < C = 0.20$ physically fires zero object-boundary events. Similarly, on unseen $84$\,mm elongated bars (vs.\ $50$\,mm training cubes), event trail extent creates a trail-length vs.\ object-length ambiguity (0.0\% SR vs.\ 70.0\% for PUMA and 75.0\% on unseen $38$\,mm small cubes). Tabletop albedo domain randomization and multi-scale event encoders are key directions for future work.

\section{Reproducibility Checklist}
\label{app:repro}

\textbf{Reproducibility.} All datasets, model weights, training scripts, and closed-loop MuJoCo evaluators are self-contained and deterministic given random seeds ($\{42, 123, 2027\}$ for multi-seed training, evaluated on seeds $2026$ and $2026{+}s$; fixed disjoint evaluation seeds $3027, 6027, 9027$ for stereo, Track~C, and OOD tests). Every experiment runs on a single workstation (1$\times$ NVIDIA RTX 4090, 32 CPU cores, 62\,GB RAM) using only open-source libraries (\texttt{PyTorch}, \texttt{MuJoCo}, \texttt{Transformers}) and offline HuggingFace weights (SigLIP-B/16 and CLIP-ViT-B/16). Full code, benchmark configs, and 720p side-by-side closed-loop comparison videos (Tracks~A--D) will be released upon publication.

\end{document}